\documentclass[11pt,letterpaper]{article}
\usepackage[margin=1in]{geometry}
\usepackage[T1]{fontenc}
\usepackage{lmodern}
\usepackage{microtype}
\usepackage{amsmath,amssymb,amsthm}
\usepackage{algorithm,algorithmic}
\usepackage{etoolbox}
\usepackage[round,authoryear]{natbib}

\usepackage{xcolor}
\usepackage{hyperref}

\hypersetup{
  colorlinks=true,
  linkcolor=blue,   
  citecolor=blue,  
  urlcolor=blue,
}
\usepackage{authblk}

\newtheorem{theorem}{Theorem}
\newtheorem{lemma}[theorem]{Lemma}
\theoremstyle{definition}
\newtheorem{definition}[theorem]{Definition}
\newtheorem{example}{Example}
\theoremstyle{remark}
\newtheorem{remark}[theorem]{Remark}
\newenvironment{keywords}
  {\par\smallskip\noindent\textbf{Keywords.}\enspace\ignorespaces}
  {\par}
\renewcommand{\algorithmicrequire}{\textbf{Input:}}
\usepackage{booktabs}
\newcommand{\one}{\mathbf{1}}

\newcommand{\Prob}{\mathbb{P}}
\DeclareMathOperator{\spn}{span}
\DeclareMathOperator{\Var}{Var}

\newcommand{\Oh}{\widetilde O}

\AtBeginEnvironment{thebibliography}{\interlinepenalty=10000}

\makeatletter
\expandafter\patchcmd\csname\string\algorithmic\endcsname
  {\labelwidth 0.5em}
  {\labelwidth\z@ \labelsep\z@
   \renewcommand{\REQUIRE}{\item[]\algorithmicrequire\ }}
  {}{\PackageError{manuscript}{Cannot align algorithmic steps}{Check the algorithmic package definition.}}
\makeatother

\title{Optimal Model-Free Sample Complexity\texorpdfstring{\\}{ }for Time-Homogeneous MDPs}
\author{Zijun Chen\thanks{These authors contributed equally.}}
\author{Chenyu Lu\protect\footnotemark[1]}
\author{Zihan Zhang\thanks{Corresponding author: zihanz@cse.ust.hk}}
\affil{Department of Computer Science and Engineering, HKUST}
\date{December 21, 2026}

\begin{document}
\raggedbottom
\setlength{\emergencystretch}{1em}
\maketitle
\begin{abstract}

We study the sample complexity of model-free algorithms for time-homogeneous Markov decision processes (MDPs) with a generative model. Specifically, we consider tabular MDPs with $S$ states and $A$ actions.
For $\gamma$-discounted MDPs, we design an algorithm that returns
an $\varepsilon$-optimal stationary policy with high probability
using $\widetilde{O}(SAH^3/\varepsilon^2)$ samples and
$O(SA\log(2H))$ memory cost\footnote{We measure memory by the number of stored scalar values.}, where $H=(1-\gamma)^{-1}$.
For weakly communicating average-reward MDPs, we obtain the same
guarantee using $\widetilde{O}(SA\operatorname{span}(h^*)/\varepsilon^2)$ samples and
$O(SA\log(2\operatorname{span}(h^*)/\varepsilon))$ space, where
$h^*$ is an optimal bias with $\operatorname{span}(h^*)\ge1$.
Both sample complexity bounds match those of model-based algorithms up to logarithmic factors.

Our method is based on value iteration with dyadic scheduling both across and within epochs. Across epochs, we refine the approximation to the optimal value function, with the error tolerance halved between successive epochs. Within each epoch, we maintain value snapshots at dyadic scales and reuse estimates of their differences across iterations, requiring only $O(SA\log(2H))$ memory. A slow update scheme limits changes in the value iterates, reducing the sample cost of estimating differences over short intervals. By controlling both the accumulated estimation error and its variation, we establish a performance guarantee for the returned stationary policy.
\end{abstract}

\begin{keywords}
Model-free reinforcement learning, generative models, discounted MDPs, weakly communicating average-reward MDPs
\end{keywords}

\section{Introduction}\label{sec:introduction}

Reinforcement learning (RL) studies how to learn policies that maximize long-term reward in environments with unknown dynamics \citep{kaelbling1996reinforcement, sutton1998reinforcement}. A central objective is to minimize the number of samples needed to learn a near-optimal policy \citep{kakade2003sample}. We study this question for time-homogeneous Markov decision processes (MDPs) under both discounted and average-reward objectives, assuming that the learner has access to a generative model. This model allows the learner to draw independent next-state samples at any chosen state-action pair. Such access separates the statistical difficulty of learning a good policy from the difficulty of reaching informative states, providing a standard framework for characterizing the sample complexity of RL \citep{azar2013minimax, sidford2018near}.

We also consider the memory required by these algorithms. Model-based methods estimate the transition probabilities and then solve the empirical MDP. For $S$ states and $A$ actions, storing a dense transition model requires $S^2A$ values, whereas storing one action-value function requires $SA$ values. We study model-free algorithms that update value estimates from samples without storing an empirical transition model or retaining the samples.

For discounted MDPs, the sample bound is $\widetilde O(SAH^3/\varepsilon^2)$ for every $0<\varepsilon<H$, where $H=(1-\gamma)^{-1}$ \citep{li2024breaking,zurek2025alt}\footnote{We hide the logarithmic factors using $\widetilde{O}(\cdot)$.}. For weakly communicating average-reward MDPs, \citet{zurek2024span} obtain $\widetilde O(SA\operatorname{span}(h^*)/\varepsilon^2)$ samples, where $h^*$ is an optimal bias function and $\operatorname{span}(h^*)\ge1$. \citet{zurek2025span} attain the same bound without prior knowledge of $\operatorname{span}(h^*)$.

For model-free methods, \citet{sidford2018near} obtain $\widetilde O(SAH^3/\varepsilon^2)$ samples for $0<\varepsilon<1$ using $O(SA)$ memory. Truncated variance-reduced value iteration \citep{jin2024truncated} uses $\widetilde O(SAH^3/\varepsilon^2+SAH^2)$ samples, where $SAH^2$ dominates when $\varepsilon>\sqrt H$. For average-reward MDPs, SAVIA+ \citep{lee2025} requires no prior bound on $\operatorname{span}(h^*)$, but uses $\widetilde O(SA\operatorname{span}(h^*)^2/\varepsilon^2)$ samples. We therefore ask:
\emph{Can model-free algorithms match the sample bounds of model-based methods using $\widetilde O(SA)$ memory?}

\subsection{Our Contributions}
We answer this question affirmatively for both discounted MDPs and weakly communicating average-reward MDPs.

\begin{theorem}\label{thm:1}
	Consider a finite discounted MDP with an $S\times A$ state-action space
	and discount factor $0<\gamma <1$. Let $H = (1-\gamma)^{-1}$. For any $0<\varepsilon<H$
	and $0<\delta<1$, with probability at least $1-\delta$,
	Algorithm~\ref{alg:2} returns a deterministic stationary policy
	$\widehat\pi$ satisfying
	$\|V_\gamma^*-V_\gamma^{\widehat\pi}\|_\infty\le\varepsilon$,
	using $\Oh(SAH^3/\varepsilon^2)$ queries to a generative model
	and $O(SA\log(2H))$ memory.
\end{theorem}

Theorem 1 attains the model-based sample bound \(\widetilde O(SAH^3/\varepsilon^2)\) over the full accuracy range \(0<\varepsilon<H\). To our knowledge, this is the first algorithm to
achieve this guarantee over the full accuracy range without storing an
empirical transition model. We present a comparison with prior work in
Table~\ref{tab:discounted-comparison}.

Write $\rho^{*}$ for the state-independent optimal average reward and $\rho^{\pi}(s)$ for the average reward of policy $\pi$ from state $s$.
\begin{theorem}\phantomsection\label{thm:2}
	Consider a finite weakly communicating average-reward MDP with an
	$S\times A$ state-action space. Let $h^*$ be an optimal bias function
	and assume $\operatorname{span}(h^*)\ge1$. For any $0<\varepsilon,\delta<1$,
	with probability at least $1-\delta$, Algorithm~\ref{alg:3} returns a
	deterministic stationary policy $\widehat\pi$ satisfying
	$\rho^*-\rho^{\widehat\pi}(s)\le\varepsilon$ for every state $s$,
	using $\Oh(SA\operatorname{span}(h^*)/\varepsilon^2)$ queries to a
	generative model and
	$O\!\left(SA\log(2\operatorname{span}(h^*)/\varepsilon)\right)$ memory.
\end{theorem}

Theorem~\ref{thm:2} matches the minimax sample complexity of
$SA\operatorname{span}(h^*)/\varepsilon^2$ up to logarithmic factors
for all $0<\varepsilon<1$. The algorithm requires no prior upper bound
on $\operatorname{span}(h^*)$ and avoids the $O(S^2A)$ memory cost of
storing a dense empirical transition model. We present a comparison
with prior work in Table~\ref{tab:average-comparison}.

\subsection{Related Work}\label{sec:related}

\paragraph{Discounted MDPs.}
For model-based algorithms, \citet{azar2013minimax} estimate $Q_\gamma^*$ to uniform error $\varepsilon$ with $\widetilde O(SAH^3/\varepsilon^2)$ samples for $0<\varepsilon<1$. This error can induce a greedy policy loss of order $H\varepsilon$ \citep{singh1994upper}. \citet{azar2013minimax} give a direct guarantee for the empirical policy over a restricted accuracy range. \citet{agarwal2020model} establish the $\widetilde O(SAH^3/\varepsilon^2)$ policy bound for $0<\varepsilon\le\sqrt H$, and \citet{li2024breaking} extend it to $0<\varepsilon<H$. \citet{zurek2025alt} obtain the full-range guarantee for the ordinary plug-in method. For nonadaptive sampling, \citet{zurek2026bracketing} obtain matching upper and information-theoretic lower bounds, including the logarithmic factor.

On the model-free side, early work establishes convergence \citep{watkins1992q,tsitsiklis1994asynchronous} and finite-sample rates \citep{kearns1998finite} for $Q$-learning. Other work studies action elimination \citep{evendar2006action}, accelerated updates \citep{azar2011speedy}, and step sizes \citep{wainwright2019cone}. For $0<\varepsilon<1$, variance reduction improves the sample bound for estimating $Q_\gamma^*$ from $\widetilde O(SAH^4/\varepsilon^2)$ for synchronous $Q$-learning \citep{li2024q} to $\widetilde O(SAH^3/\varepsilon^2)$ \citep{wainwright2019variance}. Variance-reduced value iteration \citep{sidford2018variance,sidford2018near,jin2024truncated} and regularized value iteration \citep{kozuno2022kl} give direct policy guarantees.  

\begin{table}[htbp]
	\small
	\caption{Sample and memory bounds for discounted MDPs, for $0<\varepsilon< H$.}
	\label{tab:discounted-comparison}
	\centering
	\renewcommand{\arraystretch}{1.3}
	\begin{tabular*}{\textwidth}{@{\extracolsep{\fill}}lcc@{}}
		\toprule
		Method & Sample complexity & Memory \\
		\midrule
		\citet{sidford2018near} & $\widetilde O\!\left(SA[H^3/\varepsilon^2+H^3]\right)$\footnotemark & $O(SA)$ \\
		\citet{li2024breaking} & $\widetilde O(SAH^3/\varepsilon^2)$ & $O(S^2A)$ \\
		\citet{jin2024truncated} & $\widetilde O\!\left(SA[H^3/\varepsilon^2+H^2]\right)$ & $O(SA)$ \\
		\citet{zurek2025alt} & $\widetilde O(SAH^3/\varepsilon^2)$ & $O(S^2A)$ \\
		\citet{zurek2026bracketing} & $O\!\left((SAH^3/\varepsilon^2)\log(SA/\delta)\right)$ & $O(S^2A)$ \\
		Theorem~\ref{thm:1} (\textbf{this paper}) & $\widetilde O(SAH^3/\varepsilon^2)$ & $O(SA\log(2H))$ \\
		\hline
		\textbf{Lower bound}~\citet{feng2019does} & $\Omega(SAH^3/\varepsilon^2)$ &  \\
		\bottomrule
	\end{tabular*}
	\par\smallskip
\end{table}
\footnotetext{{\citet{sidford2018near} state their guarantee only for $0<\varepsilon<1$.
		For $\varepsilon\ge 1$, we run their algorithm with target accuracy $1/2$,
		which accounts for the additional $\widetilde O(SAH^3)$ term in the table.}}

\paragraph{Average-reward MDPs.}
For model-based algorithms, \citet{wang2022reduction} use a discounted reduction to obtain a sample bound of $\widetilde O(SA\operatorname{span}(h^*)/\varepsilon^3)$. They also prove an information-theoretic lower bound of $\Omega(SA\operatorname{span}(h^*)/\varepsilon^2)$. Given an upper bound of order $\operatorname{span}(h^*)$, \citet{zurek2024span} match this lower bound up to logarithmic factors, and \citet{zurek2026bracketing} identify the sharp logarithmic factor for nonadaptive sampling. \citet{zurek2025span} attain the $\widetilde O(SA\operatorname{span}(h^*)/\varepsilon^2)$ rate without prior span knowledge by selecting the discount horizon from empirical confidence bounds. Estimating the span itself can require arbitrarily many samples \citep{tuynman2024finding}. 

Under mixing assumptions, \citet{jin2021towards} reduce policy learning to a discounted problem, and \citet{jin2024feasible} choose the discount factor without knowing the mixing time. \citet{wang2024optimal} obtain an optimal bound in terms of the uniform mixing time, and \citet{zurek2025alt} give both mixing-time and diameter bounds for direct empirical planning. Primal-dual updates \citep{wang2017primal} and mirror descent \citep{jin2020efficiently,li2025stochastic} have also been studied under ergodicity or mixing assumptions.

On the model-free side, analyses of temporal-difference learning and $Q$-learning give convergence and finite-sample guarantees \citep{abounadi2001learning,wan2021learning,zhang2021finite,jiao2026sample}. \citet{zhang2023sharper} estimate value differences with $O(SA)$ memory using a supplied span bound. Without prior span knowledge, \citet{neu2024unbounded} bound the expected policy error, and SAVIA+ \citep{lee2025} gives a high-probability policy guarantee with quadratic dependence on the span.  Recently, \citet{zurek2026optimal} obtained a model-free sample complexity
bound that is asymptotically optimal up to logarithmic factors. Its lower-order
term depends on a Bellman condition number $\kappa_{\mathrm{sh}} \ge \spn(h^*)$,
which can be arbitrarily large even when the optimal bias span is bounded.

\begin{table}[!ht]
	\small
	\caption{Sample and memory bounds for weakly communicating average-reward MDPs. Assume $0<\varepsilon<1$ and $\operatorname{span}(h^*)\ge1$.  Here $\kappa_{\mathrm{sh}}\geq \mathrm{span}(h^*)$ in~\citet{zurek2026optimal} denotes the Bellman condition number. }
	\label{tab:average-comparison}
	\centering
	\renewcommand{\arraystretch}{1.4}
	\setlength{\tabcolsep}{3pt}
	\begin{tabular*}{\textwidth}{@{\extracolsep{\fill}}p{120pt}ccp{72pt}@{}}
		\toprule
		\raggedright Method & Sample complexity & Memory & \raggedright Bias knowledge \tabularnewline
		\midrule
		\raggedright \citet{zhang2023sharper} & $\widetilde O\!\left(\frac{SA\operatorname{span}(h^*)^2}{\varepsilon^2}+\frac{S^2A\operatorname{span}(h^*)}{\varepsilon}\right)$ & $O(SA)$ & \raggedright Yes \tabularnewline
		\raggedright \citet{zurek2024span} & $\widetilde O\!\left(\frac{SA\operatorname{span}(h^*)}{\varepsilon^2}\right)$ & $O(S^2A)$ & \raggedright Yes \tabularnewline
		\raggedright  \citet{lee2025} & $\widetilde O\!\left(\frac{SA\operatorname{span}(h^*)^2}{\varepsilon^2}\right)$ & $O(SA)$ & \raggedright No \tabularnewline
		\raggedright \citet{zurek2025span} & $\widetilde O\!\left(\frac{SA\operatorname{span}(h^*)}{\varepsilon^2}\right)$ & $O(S^2A)$ & \raggedright No \tabularnewline
		\raggedright \citet{zurek2026bracketing} & $O\!\left(\frac{SA\operatorname{span}(h^*)}{\varepsilon^2}\log\frac{SA}{\delta}\right)$ & $O(S^2A)$ & \raggedright Yes \tabularnewline
        \raggedright\citet{zurek2026optimal}
& $\widetilde{O}\!\left(SA\left[
    \frac{\spn(h^*)}{\varepsilon^2}
    + \frac{\kappa_{\mathrm{sh}}^2}{\varepsilon}
  \right]\right)$
& $O(SA)$ & No \tabularnewline
		\raggedright Theorem~\ref{thm:2} (\textbf{this paper}) & $\widetilde O\!\left(\frac{SA\operatorname{span}(h^*)}{\varepsilon^2}\right)$ & $O\!\left(SA\log\frac{2\operatorname{span}(h^*)}{\varepsilon}\right)$ & \raggedright No \tabularnewline
		\hline
		\raggedright \textbf{Lower bound}\\\cite{wang2022reduction} &   $\Omega\left( \frac{SA \mathrm{span}(h^*)}{\varepsilon^2}\right)$    &  & NA \\
		\bottomrule
	\end{tabular*}
\end{table}

\section{Problem Settings}\label{sec:setting}

We consider a finite time-homogeneous Markov decision process (MDP)
$\mathcal{M}=(\mathcal{S},\mathcal{A},P,r)$, where $\mathcal{S}$ and
$\mathcal{A}$ are the state and action spaces, with
$S=|\mathcal{S}|$ and $A=|\mathcal{A}|$. The transition kernel
$P(\cdot\mid s,a)$ specifies the distribution of the next state after
taking action $a$ in state $s$, and
$r:\mathcal{S}\times\mathcal{A}\to[0,1]$ is the reward function.
Let $P_{s,a}$ denote the probability vector $P(\cdot|s,a)$. We assume that the rewards
are known and the transition kernel is unknown. The learner has access
to a generative model: at any queried state-action pair $(s,a)$, the
oracle returns a sample from $P(\cdot\mid s,a)$ using fresh randomness
independent of the query history. Queries may be chosen adaptively.

A deterministic stationary policy is a mapping
$\pi:\mathcal{S}\to\mathcal{A}$. Such policies suffice to attain
optimality for both objectives considered below. We write
$\mathbb{E}_s^\pi$ for expectation over a trajectory initialized at
$s_0=s$ and evolving according to
$a_t=\pi(s_t)$ and $s_{t+1}\sim P(\cdot\mid s_t,a_t)$.

\paragraph{Notation.}
We identify functions on $\mathcal{S}$ with vectors in
$\mathbb{R}^{\mathcal{S}}$ and write $\mathbf{1}$ for the all-ones vector.
Vector inequalities, minima, maxima, powers, and square roots are
interpreted componentwise. We use the transition notation $
    P_{s,a}v
    := \sum_{s'\in\mathcal{S}} P(s'\mid s,a)v(s')$, $
    (P_av)(s) := P_{s,a}v,$ $
    (P_\pi v)(s) := P_{s,\pi(s)}v$.
 Write $r_a(s):=r(s,a)$ and
$r_\pi(s):=r(s,\pi(s))$. The conditional variance of $v$ under
$P(\cdot\mid s,a)$ is $
    \operatorname{Var}_{s,a}(v)
    := P_{s,a}(v^2)-(P_{s,a}v)^2.$

\paragraph{Discounted MDPs.}
For a discount factor $\gamma\in[0,1)$, the value function of a policy
$\pi$ is $
    V_\gamma^\pi(s)
    := \mathbb{E}_s^\pi
       \left[\sum_{t=0}^{\infty}\gamma^t r(s_t,\pi(s_t))\right].$ 
Let $V_\gamma^*(s):=\max_\pi V_\gamma^\pi(s)$ denote the optimal
value function, and define the effective horizon by $
    H := (1-\gamma)^{-1}.$ 
Since rewards lie in $[0,1]$, $
    0 \le V_\gamma^\pi
      \le V_\gamma^*
      \le H\mathbf{1}.$   Define $
    (T_\gamma v)(s)
    := \max_{a\in\mathcal{A}}
       \bigl\{r(s,a)+\gamma\sum_{s'\in\mathcal S}P_{s,a,s'}v(s')\bigr\}$ and $
    (T_{\gamma,\pi}v)(s)
    := r(s,\pi(s))+\gamma\sum_{s'\in\mathcal S}P_{s,\pi(s),s'}v(s')$ for $v\in \mathbb{R}^S$.
The Bellman equation gives that $T_{\gamma} V^*_{\gamma} = V^*_{\gamma}$ and $T_{\gamma, \pi} V_{\gamma}^{\pi} = V_{\gamma}^{\pi}$. We also write
$Q_\gamma^*(s,a):=r(s,a)+\gamma P_{s,a}V_\gamma^*$
for the optimal action-value function.
A policy $\pi$ is $\varepsilon$-optimal for the discounted objective if $
    \|V_\gamma^*-V_\gamma^\pi\|_\infty\le\varepsilon.$ 
\paragraph{Average-reward MDPs.}
The average reward, or gain, of a stationary policy $\pi$ from an
initial state $s$ is $
    \rho^\pi(s)
    := \lim_{T\to\infty}\frac{1}{T}
       \mathbb{E}_s^\pi
       \left[\sum_{t=0}^{T-1}r(s_t,\pi(s_t))\right].$ 
We consider the average-reward objective for \emph{weakly communicating} MDPs, whose optimal average reward is independent of the initial state.
\begin{definition}[Weak-communicating MDP]\label{def:WC_MDP}
  An MDP is said {weak-communicating}, iff its state space can be partitioned into a communicating
set $\mathcal{C}$ and a possibly empty set of states that are transient
under every stationary policy. For every pair $s,s'\in\mathcal{C}$,
there exists a stationary policy under which $s'$ is reachable from $s$. 
\end{definition}

Under this setting, there exists an optimal bias function
$h^*\in\mathbb{R}^{\mathcal{S}}$ satisfying the average-reward Bellman
optimality equation $
    \rho^*\mathbf{1}+h^*
    = \max_{a\in\mathcal{A}}\bigl\{r_a+P_a h^*\bigr\}.$ 
We fix such an optimal bias function and assume
$\operatorname{span}(h^*)\ge 1$, where we define $    \operatorname{span}(v)
    := \max_{s\in\mathcal{S}} v(s)
       - \min_{s\in\mathcal{S}} v(s)$  for $v\in \mathbb{R}^S$.
A policy $\pi$ is $\varepsilon$-optimal for the average-reward
objective if $
    \rho^*-\rho^\pi(s)\le\varepsilon$ \text{for every } $s\in\mathcal{S}$.
    
\paragraph{Model-based vs.\ model-free learning.}
In this paper, we define a method as \emph{model-free} if it uses
$\widetilde O(SA)$ space throughout learning. In contrast, \emph{model-based}
algorithms typically require $\Theta(S^2A)$ space to store a dense
empirical transition model.

\paragraph{Complexity measures.} For fixed failure probability $\delta\in (0,1)$ and error threshold $\varepsilon>0$,
we seek a deterministic stationary policy $\widehat{\pi}$ that, with
probability at least $1-\delta$, is $\varepsilon$-optimal from every state $s$.  The sample complexity is defined as the total number of queries to the generative model. 

\section{Technique Overview}\label{sec:tec}

In this section, we introduce the key techniques.

\paragraph{Obstacles.}
A common approach to variance reduction is to fix a reference value
function, estimate its expectation under each transition distribution,
and reuse these estimates throughout value iteration
\citep{sidford2018near,jin2024truncated,zhang2023sharper}.
Subsequent iterations then require only an estimate of the expected
difference between the current value function and the reference.
Although reusing a reference value function makes individual updates
cheaper, it remains unclear how to obtain such a reference within
the sample budget when the error threshold is large.

\paragraph{The halving algorithm.} 
Our algorithms for discounted and average-reward MDPs share a key
\emph{halving algorithm} (see Algorithm~\ref{alg:1}) for discounted MDPs.
For a fixed discount factor, we repeatedly halve the target error until
we reach the desired accuracy. For average reward, we solve a sequence
of discounted problems with increasingly long horizons. At each horizon,
the output of the same halving procedure tells us both which policy to
use and whether the horizon is long enough to certify that policy.

Fix $\gamma$ and write $H=(1-\gamma)^{-1}$. Given an error
budget $0<u\le H$, the procedure starts from an optimistic estimate
$0\le U_0\le H\mathbf{1}$ satisfying $
U_0\ge T_\gamma U_0$ and $U_0-V_\gamma^*\le u \mathbf{1}$.
After $N=4H$ iterations, it returns a new optimistic estimate $U_{\mathrm{out}}=U_N$
and a deterministic stationary policy $\pi$ such that, with high
probability,
\begin{equation}
	U_{\mathrm{out}}\ge T_\gamma U_{\mathrm{out}},\qquad
	0\le U_{\mathrm{out}}-V_\gamma^\pi\le (u/2) \mathbf{1}.
	\label{hov:eq:halving}
\end{equation}
Moreover, the space and sample costs of this halving algorithm are bounded by \(O(SA\log(2H))\) and \(\widetilde O(SAH^3/u^2)\), respectively.
Because $V_\gamma^\pi\le V_\gamma^*\le U_{\mathrm{out}}$, the same gap controls the
error in $U_{\mathrm{out}}$ and the suboptimality of $\pi$. In particular, $U_{\mathrm{out}}$ is a
valid starting point for the next call at scale $u/2$. For a target accuracy \(\varepsilon\in (0,H)\), we run the halving algorithm at successive scales \(u=H,H/2,\ldots\) until \(u/2\le\varepsilon\), at which point the returned policy is \(\varepsilon\)-optimal.

Two key ideas underlie our halving algorithm.
First, we introduce new techniques for optimistic value iteration that efficiently reduce the value estimation error.
Second, we extract a stationary policy from these optimistic estimates without additional samples by certifying actions selected at different iterations against a common lower bound on future returns.

\subsection{Halving the Value Function}
\label{hov:sec:reuse}

We first discuss how to halve the estimation error of the optimistic
value function $U$ efficiently. Starting from $U_0=U_{\mathrm{in}}$, we perform
$4H$ iterations of value iteration to generate a sequence of
optimistic value estimates $U_0,U_1,\ldots,U_{4H}$, while preserving
the upper Bellman inequality $U_t\ge T_\gamma U_t$ throughout
the process.

\paragraph{Value iteration with dyadic decomposition.}
We use $U_0$ as our reference value function. The inequality
$U_0\ge T_\gamma U_0$ and nonnegative rewards imply
$U_0(s)\ge\gamma P_{s,a}U_0$ for \emph{every} action $a$.
Thus, along any trajectory, the discounted reference value
cannot increase in conditional expectation. This property
allows us to control the cumulative variance even when individual
transitions have high variance. We preserve the same property
for every iterate $U_t$.

We estimate $P_{s,a}U_0$ once and reuse this estimate throughout
value iteration. As $U_t$ moves away from $U_0$, estimating
$P_{s,a}(U_0-U_t)$ afresh at every iteration can become expensive.
At the other extreme, estimating only consecutive
differences would require us to accumulate as many as $4H$
estimation errors. To balance these two costs, we introduce
a dyadic decomposition of $U_0-U_t$.

Specifically, let $\mathcal D=\{2^j:j\in\mathbb{Z}_{\ge0},\ 2^j<N\}$ be the set of dyadic
block lengths, and let
$\mathcal I_t\subseteq\mathcal D$ contain the powers of two in
the binary expansion of $t$, so that $t=\sum_{b\in\mathcal I_t}b$.
We partition the interval from $0$ to $t$ into consecutive
blocks whose lengths are the elements of $\mathcal I_t$ in
decreasing order. For instance, $13=8+4+1$ gives
\[
U_0-U_{13}=(U_0-U_8)+(U_8-U_{12})+(U_{12}-U_{13}).
\]
The estimates of the first two differences, computed at
iterations $8$ and $12$, can be reused at iteration $13$.
Only the last difference requires new samples.

Let $\alpha=\min_{s} U_0(s)$, and let $\mu_0(s,a)$ estimate $P_{s,a}(U_0 - \alpha\mathbf1)$. 
$\beta_0(s,a)$ is associated confidence bound on the estimation
error. At each scale $b$, whenever $t$ is a positive multiple
of $b$, we compute an estimate $\mu_b(s,a)$ of
$P_{s,a}(U_{t-b}-U_t)$ together with its confidence bound
$\beta_b(s,a)$. We retain these quantities until the next
update at scale $b$. Since the length-$b$ block in the dyadic
decomposition always ends at the most recent multiple of $b$,
the latest estimate at each scale suffices. 
Combining the dyadic decomposition with the confidence bounds
yields the following optimistic value iteration update:
\begin{equation}
	\label{hov:eq:dyadic_update}
	\begin{aligned}
		\overline Q_t(s,a)
		&=r(s,a)+\gamma\Biggl[
		\alpha + \mu_0(s,a)+\beta_0(s,a)
		-\sum_{b\in\mathcal I_t}
		\bigl(\mu_b(s,a)-\beta_b(s,a)\bigr)
		\Biggr],\\
		\overline V_t(s)&=\max_a\overline Q_t(s,a),
		\qquad	U_{t+1}(s)=\min\{U_t(s),\overline V_t(s)\}.
	\end{aligned}
\end{equation}
With high probability, $\overline V_t\ge T_\gamma U_t$.
Consequently, the update preserves the upper Bellman inequality,
since $
U_{t+1}\ge T_\gamma U_t\ge T_\gamma U_{t+1}.$ 
Moreover, storing only the latest value function snapshot,
estimate, and confidence bound at each scale requires
$O(SA\log(2H))$ space in total.

\paragraph{Slow update.}
Under the dyadic decomposition, we estimate
$P_{s,a}(U_{t-b}-U_t)$ every $b$ iterations for each
$b\in\mathcal D$. Since smaller scales require more frequent
updates, we aim to make the sample cost of each update
proportional to $b$. To this end, we modify the update for $U_{t+1}$ in
\eqref{hov:eq:dyadic_update} so that each coordinate decreases
by at most $2u/H$ per iteration:
\begin{equation}\label{hov:eq:slow_update}
	U_{t+1}=\max\left\{U_t-(2u/H)\mathbf{1},
	\min\{U_t,\overline V_t\}\right\}.
\end{equation}
This restriction preserves the contraction guarantee in the
absence of estimation errors, since the error bound
$(1-1/H)^t u$ decreases by at most $u/H$ per iteration.
Summing the per-iteration bound over a block of length $b$ gives
$0\le U_{t-b}-U_t\le d_b\mathbf{1}$, where $d_b=2bu/H$.

To illustrate how this translates into sample savings, consider
a difference $D=U_{t-b}-U_t\in[0,d]^S$ and let $\mathcal V$
denote an upper bound on the expected discounted sum of its
one-step variances along a trajectory. The range of $D$ alone
gives $\mathcal V=O(Hd^2)$. Exploiting the upper Bellman
inequalities satisfied by both $U_{t-b}$ and $U_t$ further yields
$\mathcal V=O(Hd)$, saving a factor of $d$ when $d$ is large.
With $m$ samples per state-action pair, applying Cauchy--Schwarz
to the discounted sum of the Bernstein bounds gives an accumulated
estimation error of
\[
\widetilde O\!\left(
\sqrt{\frac{H\mathcal V}{m}}+\frac{Hd}{m}\right)
=
\widetilde O\!\left(
H\sqrt{\frac{d}{m}}+\frac{Hd}{m}\right).
\]
Thus, to control the accumulated estimation error at scale $u$,
it suffices to draw $\widetilde O(H^2d/u^2)$ samples per
state-action pair, since $u^2/H\le u$. Substituting $d_b=2bu/H$
shows that each update at scale $b$ requires
$\widetilde O(Hb/u)$ samples per state-action pair.
This linear dependence on $b$ exactly offsets the $O(H/b)$
updates at each scale, yielding a total sample cost of
$\widetilde O(SAH^2/u)$ per scale. Summing over the
logarithmically many scales, the total sample cost of estimating
the differences remains within the target budget of
$\widetilde O(SAH^3/u^2)$ for the entire range $0<u\le H$.

\paragraph{Halving the estimation error.}
We now examine the evolution of the estimation error
$\Delta_t=U_t-V_\gamma^*$ by standard arguments for value iteration. Select $a_t(s) \in \arg\max_a \overline{Q}_t(s,a)$.
Denote the estimation error at the selected action by
\[
\xi_t(s)=\overline Q_t(s,a_t(s))
-r(s,a_t(s))-\gamma P_{s,a_t(s)}U_t.
\]
By the slow update rule and the Bellman optimality equation,
\[
\Delta_{t+1}(s)
\le \max\left\{
\Delta_t(s)-2u/H,\,
\gamma P_{s,a_t(s)}\Delta_t+\xi_t(s)
\right\}.
\]
The first term corresponds to the case where the step limit binds,
while the second captures the contraction of the Bellman operator
and the additional estimation error incurred at iteration $t$.

To see how the initial error decays, consider an exact Bellman
update with $\xi_t=0$ for any $0\leq t \leq N-1$. Suppose $\Delta_t\le u(1-1/H)^t \mathbf{1}$. At a state
where the step limit binds, the error decreases by $2u/H$, while
the geometric bound decreases by only $(u/H)(1-1/H)^t$.
At every other state, Bellman contraction bounds the error by
$\gamma u(1-1/H)^t$. Both cases give
$\Delta_{t+1}\le u(1-1/H)^{t+1} \mathbf{1}$.
Unrolling the recursion in the presence of estimation errors
therefore gives
\[
\|\Delta_{N}\|_\infty
\le
\underbrace{u(1-1/H)^{N}}_{\text{remaining initial error}}
+
\underbrace{\mathcal E_{N}}_{\text{accumulated estimation error}},
\]
where $\mathcal E_{N}$ bounds the expected discounted sum of
the estimation errors $\{\xi_t\}_{t=0}^{N-1}$ incurred along the Bellman updates in
the recursion. With the variance bounds and sample allocation
discussed above, we can control $\mathcal E_{N}$ by $u/16$ with
high probability. It then follows that $
\|U_{4H}-V_\gamma^*\|_\infty
\le (e^{-4}+1/16)u<u/2.$

\subsection{Certifying a Stationary Policy from Value Estimates}
\label{hov:sec:certificate}

We next consider how to certify a stationary policy using the optimistic
value estimates. Although we can efficiently halve the error in the estimate, the optimality gap of its greedy policy can be much
larger than the remaining value error. A natural alternative is to
maintain a pessimistic estimate $L\leq V_{\gamma}^*$ to
certify the policy. However, updating the pessimistic estimate through
sampled Bellman backups makes the cumulative sampling error difficult
to control. We first explain these obstacles and then show how to construct a pessimistic value estimate and a supporting stationary policy with the desired
suboptimality guarantee.

\paragraph{Optimistic and pessimistic value iteration.}
Consider optimistic and pessimistic value iteration. The former
starts from an optimistic estimate $U_0\ge V_\gamma^*$ and updates it
downward, while the latter starts from a pessimistic estimate
$L_0\le V_\gamma^*$ and updates it upward. For a value estimate
$V$, let $\tilde{\mu}_V(s,a)$ denote the sample mean of the
next-state value and $\tilde{\beta}_V(s,a)$ its confidence bonus.
The optimistic update adds the bonus, while the pessimistic update subtracts it:
\[
\begin{aligned}
	U_{t+1}(s)
	&=\min\!\left\{U_t(s),\,
	\max_a\bigl[r(s,a)+\gamma\bigl(\tilde{\mu}_{U_t}(s,a)
	+\tilde{\beta}_{U_t}(s,a)\bigr)\bigr]\right\},\\
	L_{t+1}(s)
	&=\max\!\left\{L_t(s),\,
	\max_a\bigl[r(s,a)+\gamma\bigl(\tilde{\mu}_{L_t}(s,a)
	-\tilde{\beta}_{L_t}(s,a)\bigr)\bigr]\right\}.
\end{aligned}
\]
When the confidence bounds hold, the iterates satisfy
$L_t\le L_{t+1}\le V_\gamma^*\le U_{t+1}\le U_t$.

Although the two approaches use similar value updates, they differ
in the guarantees they provide for the resulting policy. To explain this key difference, we assume an exact Bellman update.
In this case, pessimistic value iteration gives a
direct way to certify a stationary policy. Start from $V_0=0$, set
$V_{t+1}=T_\gamma V_t$, and let $\pi_t$ be greedy with respect to
$V_t$ for each $t\geq 0$. Since rewards are nonnegative, $V_t$ is nondecreasing in $t$.
Consequently,
\[
V_{t+1}=T_{\gamma,\pi_t}V_t
\le T_{\gamma,\pi_t}V_{t+1},
\]
so $V_{t+1}\le V_\gamma^{\pi_t}\le V_\gamma^*$. Thus, whenever $V_{t+1}$ is within $\varepsilon$ of $V_\gamma^*$,
the stationary policy $\pi_t$ is
$\varepsilon$-optimal. 

For optimistic value iteration, the situation is different even when
the initial estimate $V_0=U$ satisfies $U\ge T_\gamma U$.

\begin{example}\label{exm1}
	Recall $H = (1-\gamma)^{-1}$ and $N=4H$, and consider a chain
	of states $\mathcal{S}= \{s_0,\ldots,s_{N+1}\}$. At each $s_i$ with $i\le N$, the
	forward action earns $r=\gamma^{N+1}/(2H)$ and moves to $s_{i+1}$.
	The last state $s_{N+1}$ is absorbing and has reward $r$. At $s_0$,
	a second action earns zero and returns to $s_0$. So the optimal value is $V^*_{\gamma}=Hr \mathbf{1}$.
	Start exact value iteration from the optimistic estimate
	$V_0(s_i)=Hr+1/H$ for $i\le N$ and $V_0(s_{N+1})=Hr$, which
	satisfies $V_0\ge T_\gamma V_0$. For every $t<N$, the estimates
	at $s_0$ and $s_1$ are both $Hr+\gamma^t/H$, so each of the first
	$N$ backups selects the forward action at $s_0$. After the $N$-th
	backup, however, the exact value at the end of the chain has
	propagated back to $s_1$, leaving only $s_0$ with an overestimate:
	\begin{align}
		V_N(s_0)=Hr+\gamma^N/H,
		\qquad
		V_N(s_i)=Hr \quad (1\le i\le N+1). \nonumber
	\end{align}
	Consider the stationary policy greedy with respect to $V_N$.
	At $s_0$, moving forward has estimated return $r+\gamma Hr=Hr$,
	while waiting has estimated return $\gamma V_N(s_0)=Hr+r$.
	The policy therefore waits at $s_0$ forever and earns zero.
	Its loss at $s_0$ is $\gamma^{N+1}/2$, which is much
	larger than the final value error
	$\|V_N-V_\gamma^*\|_\infty=\gamma^N/H$.
\end{example}

As Example~\ref{exm1} shows, even when we efficiently reduce the error
in an optimistic value estimate, its greedy policy can still fail to achieve the same accuracy target. Pessimistic value iteration offers a
direct way to certify a policy, but with sampled Bellman updates,
the difficulty lies in controlling the cumulative estimation error.
At iteration $t$, pessimistic value iteration maintains an estimate
$L_t$ and a policy $\pi_t$ satisfying $L_t\le T_{\gamma,\pi_t}L_t$.
This condition certifies $L_t\le V_\gamma^{\pi_t}$, but it does not
provide the uniform control over actions needed to bound the cumulative variance.

In contrast, each optimistic iterate satisfies $U_t\ge T_\gamma U_t$.
Since rewards are nonnegative, this implies
$U_t(s)\ge\gamma P_{s,a}U_t$ for every $(s,a)$, allowing us to bound
the cumulative variance along any trajectory. We therefore combine
the two approaches by reusing the optimistic Bellman estimates to
construct a pessimistic value estimate and certify the resulting
stationary policy.

\paragraph{Constructing the policy alongside optimistic value iteration.}
To see the idea, first consider exact Bellman updates
$U_{t+1}=T_\gamma U_t$ for $0\leq t \leq N -1$. Assume that $ 0 \leq U_0 - V_{\gamma}^* \leq u \mathbf{1}$.
It then holds that $U_0 - 2u  \mathbf{1}\leq V_{\gamma}^* - u \mathbf{1}$ and $
(T_\gamma)^t(U_0-2u \mathbf{1})
=U_t-2u\gamma^t\mathbf{1}\le V_\gamma^*.$ Define $L_t = U_t - 2u \gamma^t \mathbf{1}$. Then $L_{t+1}=T_\gamma L_t$ is a pessimistic estimate of $V_\gamma^*$. Since $L_t$ differs
from $U_t$ by a constant across states, any action $a_t(s)$ greedy
with respect to $U_t$ is also greedy with respect to $L_t$. Thus,
the optimistic update supplies both an action and its pessimistic
score:
\begin{align}
	L_{t+1}(s)
	=r(s,a_t(s))+\gamma P_{s,a_t(s)}L_t
	=U_{t+1}(s)-2u\gamma^{t+1}.
\end{align}

For each state $s$, choose $t(s)\in\arg\max_{0\le t<N}L_{t+1}(s)$
and set $L(s)=L_{t(s)+1}(s)$ and $\pi(s)=a_{t(s)}(s)$.
By construction, $L$ dominates $L_1,\ldots,L_N$. It also dominates
$L_0$, since $2\gamma^N\le 1/2$ and $
L_0\le V_\gamma^*-u\mathbf{1}
\le V_\gamma^*-2u\gamma^N\mathbf{1}\le L_N.$ 
Thus, at every state $s$,
\[
L(s)=r(s,\pi(s))+\gamma P_{s,\pi(s)}L_{t(s)}
\le r(s,\pi(s))+\gamma P_{s,\pi(s)}L.
\]
Hence $L\le T_{\gamma,\pi}L$ and therefore $L\le V_\gamma^\pi$. We then obtain
\[
V_\gamma^*-V_\gamma^\pi
\le U_N-V_\gamma^\pi
\le U_N-L \leq U_N - L_N
=2u\gamma^N \mathbf{1}
\le (u/2) \mathbf{1},
\]
which proves that $\pi$ is $u/2$-optimal.

With sampled Bellman updates, we also account for the sampling error
in the optimistic estimates. At each state $s$, choose $a_t(s)\in\arg\max_a \overline Q_t(s,a)$. Let $W_t(s)$ denote a bound on the cumulative overestimation due to
sampling, with $W_t$ to be specified later.
Starting from
$\tilde{L}_0=0$ and $\pi(s)\in\arg\max_a r(s,a)$, we update
\begin{equation}
	\label{hov:eq:score}
	C_t(s)=\overline Q_t(s,a_t(s))-W_t(s)-2u \gamma^{t+1},
	\qquad
	\tilde{L}_{t+1}(s)=\max\{\tilde{L}_t(s),C_t(s)\}.
\end{equation}
Whenever $C_t(s)>\tilde{L}_t(s)$, we set $\pi(s)=a_t(s)$. In this way, the same argument gives
$L\le T_{\gamma,\pi}L$ for $L=\tilde L_N$ with high probability,
so $L\le V_\gamma^\pi$. Since $\|W_{N-1}\|_\infty\le u/16$,
the final update yields
\[
U_N-V_\gamma^\pi
\le U_N-L
\le W_{N-1}+2u\gamma^N\mathbf{1}
\le (u/2)\mathbf{1}.
\]

\paragraph{Design of the cumulative error bound $W_t$.} 
As described in \eqref{hov:eq:score}, the term $W_t(s)$ should
account for the cumulative overestimation. At iteration $t$, the one-step
overestimation at $(s,a)$ is
\[
e_t(s,a)=\overline Q_t(s,a)-r(s,a)-\gamma P_{s,a}U_t.
\]
Starting from $s$, the contribution of each state-action pair depends
on how often the policy visits it and how far in the future those
visits occur. We therefore design $W_t(s)$ to bound the discounted
sum of these errors under the worst policy $
\sup_{\pi}\mathbb E_s^\pi\!\left[
\sum_{k=0}^{\infty}\gamma^k e_t(s_k,a_k)
\right].$

For simplicity, set aside the dyadic decomposition and suppose the
one-step error takes the form
$e_t(s,a)=\gamma\sqrt{\operatorname{Var}_{s,a}(U_t)/N_{\mathrm{sample}}}$,
where $N_{\mathrm{sample}}$ is the number of samples per state-action
pair. Substituting this expression into the discounted error sum and
applying Cauchy--Schwarz gives, for any policy $\pi$,
\[
\mathbb E^\pi\!\left[\sum_{k\ge0}\gamma^k e_t(s_k,a_k)\bigm| s_0=s\right]
\le
\sqrt{\frac{H}{N_{\mathrm{sample}}}
	\mathbb E^\pi\!\left[\sum_{k\ge0}\gamma^k
	\gamma^2\operatorname{Var}_{s_k,a_k}(U_t)\bigm| s_0=s\right]}.
\]

Following classical arguments, we can bound the total discounted
variance under any policy $\pi$ as
\[
\mathbb E^\pi\!\left[\sum_{k\ge0}\gamma^k
\gamma^2\operatorname{Var}_{s_k,a_k}(U_t)\bigm| s_0=s\right]
\le 2dU_t(s)-\gamma D_t(s)^2,
\]
where $D_t=U_t-(\min_{s'} U_t(s'))\mathbf{1}$ and
$d=\operatorname{span}(U_t)>0$. This bound on the cumulative variance uses the key property
that $U_t(s)\ge\gamma P_{s,a}U_t$ for every state-action pair $(s,a)$. 
We can therefore take
\[
W_t(s)=\sqrt{\frac{H}{N_{\mathrm{sample}}}
	\bigl(2dU_t(s)-\gamma D_t(s)^2\bigr)}.
\]
With the dyadic decomposition, we obtain $W_t$ by summing the
corrections for the initial reference estimate and the individual
dyadic scales.

Interestingly, the resulting bound $W_t$ also admits a recursive 
interpretation. Specifically, for every state-action pair $(s,a)$, 
we have $
    W_t(s) \geq e_t(s,a) + \gamma P_{s,a}W_t.$  This additional property, which need not hold for a general upper
bound on the cumulative error, plays a key role in certifying the
stationary policy.

\section{Algorithm}\label{sec:halving}

We present three algorithms in this section. Algorithm~\ref{alg:1} gives the
halving procedure. Algorithms~\ref{alg:2} and~\ref{alg:3} use this procedure
to solve discounted and average-reward MDPs, respectively.

\subsection{The Halving Algorithm}\label{sec:algorithm1}

\paragraph{Overview of Algorithm~\ref{alg:1}.}
Given $0<u\le H$ and an optimistic estimate $0\le U_0\le H \mathbf1$ satisfying
$U_0\ge T_\gamma U_0$ and $U_0-V_\gamma^*\le u \mathbf1$,
Algorithm~\ref{alg:1} returns $(U,\pi)$ after $4H$ iterations.
With high probability, $U\ge T_\gamma U$ and $U-V_\gamma^\pi\le(u/2) \mathbf1$.

\paragraph{Parameter settings.}
Let $H=(1-\gamma)^{-1}$ and set
$\kappa=\lceil\log_2(256SAH\lceil\log_2(H/\varepsilon)\rceil/\delta)\rceil$
and $\mathcal D=\{1,2,4,\ldots\}\cap[1,4H-1]$.
For the reference estimate, set $\alpha=\min_s U_0(s)$,
$d_0=\operatorname{span}(U_0)$, and
$m_0=\max\{2,\lceil2^{24}\kappa H^2d_0/u^2\rceil\}$.
For each $b\in\mathcal D$, set $d_b=2bu/H$ and
$m_b=\lceil2^{24}\kappa^3Hb/u\rceil$.

\paragraph{Estimators and error bounds.}
Given $D\in[0,d]^S$ fixed before sampling, $\mathsf{Estimate}(D,d,m,\kappa)$
draws $m\ge2$ fresh independent samples $s_i\sim P(\cdot\mid s,a)$ at each
$(s,a)$ and returns  two vectors $(\mu, \beta)$, where $
\mu(s,a)=\frac1m\sum_{i=1}^m D(s_i)$,  $\hat{v}(s,a)=\frac1{m-1}\sum_{i=1}^m\bigl(D(s_i)-\mu(s,a)\bigr)^2$, and $
\beta(s,a)=\sqrt{\frac{2\widehat v(s,a)\kappa}{m}}+\frac{7d\kappa}{3(m-1)}.$ Moreover,  the mean and variance are computed online. 
In the case $d=0$, set $\mu=\widehat v=\beta=0$ without sampling.
For $0\le G\le F\le9H \mathbf1$ with $0\le F-G\le d \mathbf1$,  define
\begin{equation}\label{eq:12}
	\mathsf{Err}(F,G;d,m)
	=16\sqrt{\frac{H\kappa}{m}\left(2dF-\gamma(F-G)^2\right)}
	+\frac{16Hd\kappa}{m} \mathbf1 .
\end{equation}
In \eqref{eq:12}, all operations on vectors, including addition, scalar multiplication, squaring, and taking square roots, are understood \textbf{coordinatewise}.

\paragraph{Initialization.}
Compute $(\mu_0,\beta_0)=\mathsf{Estimate}(U_0-\alpha\mathbf1,d_0,m_0,\kappa)$
and $w_0=\mathsf{Err}(U_0,\alpha\mathbf1;d_0,m_0)$ once.
For each $b\in\mathcal D$, let $\mathrm{Snap}_b$ denote the value function stored at scale $b$.
Initialize $\mathrm{Snap}_b=U_0$, $\mu_b=\beta_b=0$, and
$w_b=0$. For each state $s$, initialize $L(s)=0$ and
choose $\pi(s)\in\arg\max_a r(s,a)$.

\paragraph{Dyadic decomposition and slow update.}
As described in Section~\ref{sec:tec}, we combine a dyadic decomposition
with a slow update of $U_t$. Recall that
$\mathcal D=\{2^j:j\in\mathbb Z_{\ge0},\,2^j<N\}$, where $N=4H$.
At $t=0$, set $\mathcal I_0=\varnothing$ and retain the initial values of
$\mathrm{Snap}_b,\mu_b,\beta_b,w_b$ at every scale. The first Bellman
estimate therefore uses only the reference upper bound,
$\overline Q_0(s,a)=r(s,a)+\gamma[\alpha+\mu_0(s,a)+\beta_0(s,a)]$. 
Now fix $0<t<N$. For each $b\in\mathcal D$, let
$j_b(t)=b\lfloor t/b\rfloor$, and define
$\mathcal I_t=\{b\in\mathcal D:\lfloor t/b\rfloor\text{ is odd}\}$.
Then
\[
U_0-U_t=\sum_{b\in\mathcal I_t}
\bigl(U_{j_b(t)-b}-U_{j_b(t)}\bigr).
\]
For all $b\in\mathcal D$ such that $b\mid t$, use the stored snapshot
$\mathrm{Snap}_b=U_{t-b}$ to compute
\[
\begin{aligned}
	(\mu_b,\beta_b)&\gets\mathsf{Estimate}(\mathrm{Snap}_b-U_t,d_b,m_b,\kappa),\\
	w_b&\gets \mathsf{Err}\bigl(\mathrm{Snap}_b+(2tu/H)\mathbf1,\,
	U_t+(2tu/H)\mathbf1;d_b,m_b\bigr).
\end{aligned}
\]
Then set $\mathrm{Snap}_b\gets U_t$ for each such $b$. As discussed in Section~\ref{sec:tec}, $w_b$ bounds the cumulative estimation error at scale $b$.

Then we  compute the optimistic action values as in \eqref{eq:def1}:
\[
\begin{aligned}
	\overline Q_t(s,a)
	&=r(s,a)+\gamma\Bigl[\alpha+\mu_0(s,a)+\beta_0(s,a)
	-\sum_{b\in\mathcal I_t}\bigl(\mu_b(s,a)-\beta_b(s,a)\bigr)\Bigr],\\
\end{aligned}
\]
and define $\overline V_t(s)=\max\nolimits_a\overline Q_t(s,a)$. 
Applying the slow update,  we compute the iteration as:
\[
U_{t+1}(s)=\max\bigl\{0,\,U_t(s)-2u/H,\,
\min\{U_t(s),\overline V_t(s)\}\bigr\}.
\]

\paragraph{Policy update.}
Form $W_t=w_0+\sum_{b\in\mathcal D}w_b$ using all stored corrections. Choose $a_t(s) \in \arg\max_{a}\overline{Q}_t(s,a)$ for all $s\in \mathcal{S}$.
At each state $s$, the score of $a_t(s)$ is
$\overline V_t(s)-W_t(s)-2u(1-1/H)^{t+1}$.
If the score exceeds $L(s)$, store it in $L(s)$ and set $\pi(s)=a_t(s)$
as in \eqref{eq:policy_update}. We will prove that, with high probability, the final estimate $L$ satisfies
$L\le T_{\gamma,\pi}L$ and therefore lower-bounds the value of the
returned policy, $L\le V_\gamma^\pi$.
\paragraph{Sample and space complexity.}
Scale $b$ is refreshed fewer than $4H/b$ times at a cost of $SA m_b$ samples per
refresh, for a total of $O(SA\kappa^3H^2/u)$ samples per scale.
Summing over $|\mathcal D|\le\kappa$ scales and including the reference estimate
gives a sample bound of $O\!\left(SA\left[\kappa H^2\operatorname{span}(U_0)/u^2+\kappa^4H^2/u\right]\right)$,
which simplifies to $\widetilde O(SAH^3/u^2)$ since $\operatorname{span}(U_0)\le H$ and $u\le H$.
Each scale stores $\mathrm{Snap}_b,w_b\in\mathbb R^S$ and $\mu_b,\beta_b\in\mathbb R^{S\times A}$,
so the total space is $O(SA\log(2H))$.

\paragraph{Time complexity.}
Each sample takes $O(1)$ time to draw and process. Summing the refresh costs over
$b\in\mathcal D$ and including initialization and $O(SA|\mathcal D|)$ additional
work per iteration gives a total running time of
$O\!\left(SA\left[\kappa H^2\operatorname{span}(U_0)/u^2+\kappa^4H^2/u\right]\right)$.
Algorithms~\ref{alg:2} and~\ref{alg:3} incur only $O(S)$ overhead per subroutine
call, so their total running times are $\widetilde O(SAH^3/\varepsilon^2)$
and $\widetilde O(SA\operatorname{span}(h^*)/\varepsilon^2)$, respectively.

\begin{algorithm}[!ht]
	\small
	\caption{$\mathsf{Halve}(H,u,U_0)$}\label{alg:1}
	\begin{algorithmic}
		\REQUIRE Scale $0<u\le H$, $0\le U_0\le H\one$ such that $U_0\ge T_\gamma U_0$, and $U_0-V_\gamma^*\le u\one$. Confidence parameter $\kappa$ supplied by the current call to $\mathsf{{DiscountSolve}}$.
		\STATE \textbf{Initialization:} $L\gets0$; $\pi(s)\in\arg\max_a r(s,a)$, $\forall s\in\mathcal S$
		\STATE $d_0\gets\operatorname{span}(U_0)$; \, $m_0\gets\max\{2,\lceil2^{24}\kappa H^2d_0/u^2\rceil\}$;\, $\alpha\gets\min_s U_0(s)$
		\STATE $(\mu_0,\beta_0)\gets\mathsf{Estimate}(U_0-\alpha\mathbf1,d_0,m_0,\kappa)$;\, $w_0\gets  \operatorname{Err}(U_0,\alpha \textbf{1}; d_0, m_0)$
		\FOR{$b\in\mathcal D$}
		\STATE $d_b\gets 2bu/H$; $m_b\gets\lceil2^{24}\kappa^3Hb/u\rceil$
		\STATE $\mathrm{Snap}_b\gets U_0$; $\mu_b\gets0$; $\beta_b\gets0$; $w_b\gets 0$
		\ENDFOR
		\FOR{$t=0,\ldots,4H-1$}
		\IF{$t>0$}
		\FOR{$b\in\mathcal D$ such that $b\mid t$}
		\STATE $(\mu_b,\beta_b)\leftarrow\mathsf{Estimate}(\mathrm{Snap}_b-U_t,d_b,m_b,\kappa)$
		\STATE $w_b\leftarrow \mathsf{Err}(\mathrm{Snap}_b+(2tu/H)\mathbf1,U_t+(2tu/H)\mathbf1;d_b,m_b)$
		\STATE $\mathrm{Snap}_b\gets U_t$
		\ENDFOR
		\ENDIF
		\STATE $W_t\gets w_0+\sum_{b\in\mathcal D}w_b$
		\STATE $\mathcal I_t\gets\{b\in\mathcal D:\lfloor t/b\rfloor\text{ is odd}\}$
		\STATE \begingroup
		\setlength{\abovedisplayskip}{3pt}
		\setlength{\belowdisplayskip}{3pt}
		\setlength{\abovedisplayshortskip}{3pt}
		\setlength{\belowdisplayshortskip}{3pt}
		\setlength{\jot}{2pt}
		\begin{align}
			&\overline Q_t(s,a)=r(s,a)+\gamma\Bigl[\alpha+\mu_0(s,a)+\beta_0(s,a)-\sum_{b\in\mathcal I_t}(\mu_b(s,a)-\beta_b(s,a))\Bigr], \label{eq:def1}
			\\  &\overline V_t(s)=\max_a\overline Q_t(s,a),\qquad
			a_t(s)\in\arg\max_a\overline Q_t(s,a); \label{eq:defv}
			\\ & U_{t+1}\gets\max\{0,U_t-(2u/H)\mathbf1,\min(U_t,\overline V_t)\}\label{eq:slow_update}
		\end{align}
		\endgroup
		\FOR{$s\in\mathcal S$}
		\IF{$\overline V_t(s)-W_t(s)-2u(1-1/H)^{t+1}>L(s)$}
		\STATE \refstepcounter{equation}\label{eq:policy_update}$L(s)\gets\overline V_t(s)-W_t(s)-2u(1-1/H)^{t+1}$; $\pi(s)\gets a_t(s)$\hfill\textup{(\theequation)}
		\ENDIF
		\ENDFOR
		\ENDFOR
		\RETURN $\{U_{4H},\pi\}$
	\end{algorithmic}
\end{algorithm}

\subsection{Discounted and Average-Reward MDPs}\label{sec:reductions}

\paragraph{Discounted MDPs.}
For a fixed discount factor $\gamma$, recall that $H=(1-\gamma)^{-1}$ and define
$K=\lceil\log_2(H/\varepsilon)\rceil$. Algorithm~\ref{alg:2} starts
from $U=H \mathbf1$ and calls $\mathsf{Halve}$ (Algorithm~\ref{alg:1})
at scales $u=H,H/2,\ldots,H/2^{K-1}$. All $K$ calls use the same
confidence parameter $\kappa=\lceil\log_2(256SAHK/\delta)\rceil$,
where $\delta$ is the failure budget for the entire discounted solve.

At scale $u$, Lemma~\ref{thm:3} guarantees that the returned pair
$(U,\pi)$ satisfies $U\ge T_\gamma U$ and
$0\le U-V_\gamma^\pi\le(u/2)\mathbf1$. Since
$V_\gamma^\pi\le V_\gamma^*\le U$, this $U$ is a valid input at
scale $u/2$. With probability at least $1-\delta$, all $K$ calls
succeed and the final pair satisfies
$0\le V_\gamma^*-V_\gamma^\pi\le U-V_\gamma^\pi
\le(H/2^K)\mathbf1\le\varepsilon\mathbf1$.
Summing the sample bounds over the $K$ calls and reusing their
storage gives the complexity bounds in Theorem~\ref{thm:1}.

\begin{algorithm}[ht]
	\caption{$\mathsf{DiscountSolve}(H,\varepsilon)$}\label{alg:2}
	\begin{algorithmic}[1]
		\REQUIRE Horizon $H\ge1$, target accuracy $0<\varepsilon<H$,
		and failure budget $0<\delta<1$ for this call.
		\STATE $U\gets H\mathbf1$, \quad $K\gets\lceil\log_2(H/\varepsilon)\rceil$, \quad $\kappa\gets\lceil\log_2(256SAHK/\delta)\rceil$
		\FOR{$i=0,\ldots,K-1$}
		\STATE $u\gets H/2^i$
		\STATE $(U,\pi)\gets\mathsf{Halve}(H,u,U)$
		\ENDFOR
		\RETURN $(U,\pi)$
	\end{algorithmic}
\end{algorithm}

\paragraph{Average-reward MDPs.}
Algorithm~\ref{alg:3} calls $\mathsf{DiscountSolve}$ at successively
larger horizons $H_k=2^{k+1}$, starting at $k=0$. Each call uses discount
factor $\gamma_k=1-1/H_k$, target accuracy $\varepsilon H_k/8$,
and failure budget $\delta_k=\delta/2^{k+1}$. Since
$\sum_{k\ge0}\delta_k=\delta$, all executed calls satisfy their
discounted guarantees with probability at least $1-\delta$.

On this event, the pair $(U,\pi)$ returned at horizon $H_k$ satisfies
$\rho^*-\rho^\pi(s)\le\operatorname{span}(U)/H_k+\varepsilon/8$
for every state $s$. Thus, $\operatorname{span}(U)/H_k\le7\varepsilon/8$
certifies that $\pi$ is $\varepsilon$-optimal. Otherwise, Algorithm~\ref{alg:3}
doubles the horizon. The proof of Theorem~\ref{thm:2} shows
that the test succeeds by the first horizon $H_k\ge8\operatorname{span}(h^*)/\varepsilon$.

\begin{algorithm}[htbp]
	\caption{$\mathsf{AverageSolve}(\varepsilon)$}\label{alg:3}
	\begin{algorithmic}
		\REQUIRE Target accuracy $0<\varepsilon<1$ and failure budget $0<\delta<1$.
		\FOR{$k=0,1,2,\ldots$}
		\STATE $H_k\gets 2^{k+1}$, \quad $\delta_k\gets\delta/2^{k+1}$
		\STATE $(U,\pi)\gets\mathsf{DiscountSolve}(H_k,\varepsilon H_k/8)$
		with failure budget $\delta_k$
		\IF{$\operatorname{span}(U)/H_k\le7\varepsilon/8$}
		\RETURN $\pi$
		\ENDIF
		\ENDFOR
	\end{algorithmic}
\end{algorithm}
\section{Analysis}\label{sec:analysis}

In this section, we present the proofs of Theorem~\ref{thm:1} and~\ref{thm:2}.

\subsection{Discounted MDPs}

In Algorithm~\ref{alg:2}, we repeatedly call Algorithm~\ref{alg:1} to halve the accuracy of the error estimate.
 Each call to Algorithm~\ref{alg:1} reduces the bound on $U-V_\gamma^*$ from $u$ to $u/2$, while also ensuring $V_\gamma^*-V_\gamma^\pi\le(u/2)\mathbf1$, as established in Lemma~\ref{thm:3} below. Thus, Algorithm~\ref{alg:2} repeatedly halves $u$ until the returned policy satisfies $\|V_\gamma^*-V_\gamma^\pi\|_\infty\le\varepsilon$. Since $\operatorname{span}(U_0)\le H$ and $u\le H$, each call requires at most $\widetilde O(SAH^3/u^2)$ samples. As $u$ decreases by half after each call, the sample cost increases geometrically, and the total is dominated by the final call, which uses $\varepsilon<u\le2\varepsilon$. Hence, the total sample complexity is $\widetilde O(SAH^3/\varepsilon^2)$. Since Algorithm~\ref{alg:2} retains only $U,\pi$ between calls and reuses the remaining storage, its memory complexity remains $O(SA\log(2H))$, as in Lemma~\ref{thm:3}. The full proof is postponed to Appendix~\ref{app:D}.

\subsection{Average-Reward MDPs}

 Algorithm~\ref{alg:3} calls Algorithm~\ref{alg:2} with $H=2,4,8,\ldots$, discount factor $\gamma=1-1/H$, and target accuracy $\varepsilon H/8$. Recall that Algorithm~\ref{alg:3} stops when $\operatorname{span}(U)/H+\varepsilon/8\le\varepsilon$. With high probability, the returned $U,\pi$ satisfy $U\ge T_\gamma U$ and $0\le U-V_\gamma^\pi\le(\varepsilon H/8)\mathbf1$. Using the Bellman inequalities and telescoping, we obtain $\rho^*\le\max_s U(s)/H$ and $\rho^\pi(s)\ge\min_s V_\gamma^\pi(s)/H\ge\min_s U(s)/H-\varepsilon/8$. Thus, the stopping condition guarantees $\rho^*-\rho^\pi(s)\le\varepsilon$ for every $s$. Moreover, the optimal bias equation gives $\operatorname{span}(V_\gamma^*)\le2\operatorname{span}(h^*)$. Since $V_\gamma^*\le U\le V_\gamma^*+(\varepsilon H/8) \mathbf1$, we have $
{\operatorname{span}(U)}/H+{\varepsilon}/{8}\le {2\operatorname{span}(h^*)}/{H}+{\varepsilon}/{4}.$ 
Hence, the stopping condition is satisfied whenever $H\ge8\operatorname{span}(h^*)/\varepsilon$, although Algorithm~\ref{alg:3} does not require knowledge of $\operatorname{span}(h^*)$. Since $H$ doubles, the largest executed horizon is less than $16\operatorname{span}(h^*)/\varepsilon$.

For each call to Algorithm~\ref{alg:1}, $U_0-V_\gamma^*\le u\mathbf1$ implies $\operatorname{span}(U_0)\le2\operatorname{span}(h^*)+u$. Summing the sample bounds as Algorithm~\ref{alg:2} halves $u$ gives $\widetilde O(SA[\operatorname{span}(h^*)/\varepsilon^2+H/\varepsilon])$ samples for each horizon $H$. Since the horizons double and their sum is less than $32\operatorname{span}(h^*)/\varepsilon$, the total sample complexity is $\widetilde O(SA\operatorname{span}(h^*)/\varepsilon^2)$. Reusing storage gives memory complexity $O(SA\log(2\operatorname{span}(h^*)/\varepsilon))$. Assigning failure probability $\delta/2^{k+1}$ to the call with $H=2^{k+1}$ ensures an overall success probability of at least $1-\delta$. The full proof is postponed to Appendix~\ref{app:E}.

\begin{remark}[Finite-precision storage] Let $\kappa_k$ denote the confidence parameter used in the $k$-th
call to $\mathsf{DiscountSolve}$. Since the largest executed horizon
is at most $16\operatorname{span}(h^*)/\varepsilon$ with probability
at least $1-\delta$, we have
$\kappa_k=O(\log(SA\operatorname{span}(h^*)/(\delta\varepsilon)))$
uniformly over all executed calls on this event.
To implement Algorithm~\ref{alg:1} in finite precision, we use a grid containing 
$0$ and $H$ with mesh size $\eta \asymp \varepsilon/[H^2(\kappa_k+1)]$. 
We accumulate sample sums and sums of squares exactly in grid units 
and compute each bonus and correction, including its square-root term, 
to within absolute error $\eta$ before storage. We round confidence 
intervals outward, optimistic updates upward, and policy scores downward.
	Each update combines at most $\kappa_k+1$ estimates, so rounding adds
	at most $O((\kappa_k+1)\eta)$ to the slack at each step of the induction
	in \eqref{eq:halve-common-L}. After $N=4H$ steps, the terminal bound
	and the policy certificate therefore satisfy
	\begin{align}
	U_N-L &\le
	\bigl[(1/16+2e^{-4})u+O(H(\kappa_k+1)\eta)\bigr]\one,
\\	L &\le T_{\gamma,\pi}L+O(H(\kappa_k+1)\eta)\one.
	\end{align}
	Iterating the second inequality gives
	$L\le V_\gamma^\pi+O(H^2(\kappa_k+1)\eta)\one$.
	Since $u\ge \Omega(\varepsilon)$ at every halving call, the chosen mesh ensures
	$U_N-V_\gamma^\pi\le(u/2)\one$.
	At this precision, each stored scalar requires
	$O(\log(SAH^2/(\delta\varepsilon)))$ bits. Multiplying the memory
	bound by this factor at the largest horizon used gives the
	corresponding bit complexity.
\end{remark}

\subsection{The Proof of Halving Algorithm}

In this section, we list the key lemmas in the halving step (Algorithm~\ref{alg:1}). The main result of the halving step is presented in the following key lemma. Recall $N = 4H$ and  set
$K=\lceil\log_2(H/\varepsilon)\rceil$.

\begin{lemma}\phantomsection\label{thm:3}
	 Suppose that
	$0\le U_0\le H\mathbf1$, $U_0\ge T_\gamma U_0$, and
	$U_0-V_\gamma^*\le u\mathbf1$.
	With probability at least $1-\delta/K$, Algorithm~\ref{alg:1}
	returns an estimate $U$ and a deterministic stationary policy $\pi$
	satisfying $
	0\le U\le H\mathbf1$, $U\ge T_\gamma U$ and $
	0\le U-V_\gamma^\pi\le (u/2)\mathbf1.$ 
	The algorithm uses
	$O\!\left(SA\left[\kappa H^2\operatorname{span}(U_0)/u^2
	+\kappa^4 H^2/u\right]\right)$ samples and
	$O(SA\log(2H))$ memory.
\end{lemma}

\begin{proof}
We start with introducing some additional notations in the algorithm. 
\paragraph{Additional notations.}  For each $0\leq t < N$ and $b\in \mathcal{D}$, we use  $w_b^t, \beta_b^t, \mu_b^t$ to denote the value of $w_b$, $\beta_b$ and $\mu_b$ at the end of the $t$-th value iteration, respectively.  Let $\operatorname{Snap}_b^t$ be the value of $\operatorname{Snap}_b$ before the $t$-th round.
	Let $\mathcal E_0$ be the event that, for every $1\leq t < N$ and $b\mid t, b\in \mathcal{D}$, the call to
	$(\mu_b^t,\beta_b^t) = \mathsf{Estimate}(\operatorname{Snap}^t_b - U_t,d_b,m_b,\kappa)$ satisfies
	\[
	|\mu_b^t(s,a)-P_{s,a} D_b^t|
	\le \beta_b^t(s,a)
	\le 8\left(\sqrt{\frac{\kappa\operatorname{Var}_{s,a}(D_b^t)}{m_b}}
	+\frac{d_b\kappa}{m_b}\right)
	\]
    for all $(s,a)$ pair, where $D_b^t = \operatorname{Snap}^t_b - U_t$. For the reference estimate
$(\mu_0,\beta_0)=\mathsf{Estimate}(U_0-\alpha\mathbf{1},d_0,m_0,\kappa)$,
let $\mathcal{E}_1$ be the event that, for every $(s,a)$,
\begin{align}
    \left|\mu_0(s,a)-P_{s,a}(U_0-\alpha\mathbf{1})\right|
    \leq \beta_0(s,a)
    \leq 8\left(
    \sqrt{\frac{\kappa\operatorname{Var}_{s,a}(U_0)}{m_0}}
    +\frac{d_0\kappa}{m_0}
    \right).
    \nonumber
\end{align} Let $\mathcal{E} = \mathcal{E}_0 \cap \mathcal{E}_1$.
Since there there are at most
$1+\sum_{b\in\mathcal D}\lfloor(N-1)/b\rfloor<2N=8H$
calls to $\mathsf{Estimate}$,
	applying Lemma~\ref{lem:1} and taking a union bound  gives $\Pr[\mathcal E]\ge1-\delta/K$.
	We work on $\mathcal E$ below.

	\paragraph{Optimism of the value iteration.} Recall that $\mathcal I_t=\{b\in\mathcal D:\lfloor t/b\rfloor
\text{ is odd}\}$.
	Following the update  in \eqref{eq:def1}, we have that  
\begin{align}
    &\overline Q_t(s,a)-r(s,a)-\gamma P_{s,a}U_t
    \nonumber\\
    &=\gamma\left[\alpha+\mu_0(s,a)+\beta_0(s,a)
    -\sum_{b\in\mathcal I_t}
    \left(\mu_b^t(s,a)-\beta_b^t(s,a)\right)
    -P_{s,a}U_t\right]
    \nonumber\\
    &=\gamma\left[\mu_0(s,a)+\beta_0(s,a)
    -P_{s,a}(U_0-\alpha\mathbf{1})\right]+\gamma\sum_{b\in\mathcal I_t}
    \left[P_{s,a}D_b^{j_b(t)}
    -\mu_b^t(s,a)+\beta_b^t(s,a)\right].
    \nonumber
\end{align}
Under the concentration event $\mathcal E$, we have
\begin{align}
    0\leq\;&\mu_0(s,a)+\beta_0(s,a)
    -P_{s,a}(U_0-\alpha\mathbf{1})
    \leq 2\beta_0(s,a),
    \nonumber\\
    0\leq\;&P_{s,a}D_b^{j_b(t)}
    -\mu_b^t(s,a)+\beta_b^t(s,a)
    \leq 2\beta_b^t(s,a)
    \qquad \forall b\in\mathcal I_t.
    \nonumber
\end{align}
Combining the above inequalities yields
\begin{align}
    0\leq \overline Q_t(s,a)-r(s,a)-\gamma P_{s,a}U_t
    \leq 2\gamma\left(\beta_0(s,a)
    +\sum_{b\in\mathcal I_t}\beta_b^t(s,a)\right).
    \nonumber
\end{align}
As a result, $\overline V_t\ge T_\gamma U_t$. Suppose
	$U_t\ge T_\gamma U_t$. Since $U_{t+1}\le U_t$, the slow update gives
	\[
	U_{t+1}\ge\min\{U_t,\overline V_t\}
	\ge T_\gamma U_t\ge T_\gamma U_{t+1}.
	\]
	The input assumption establishes the base case $U_0 \geq T_{\gamma} U_0$. Thus
	$U_t\ge T_\gamma U_t$ and $U_t\ge V_\gamma^*$ for all $t\le N$.
	We also have that  $\overline V_t\ge T_\gamma U_t\ge V_\gamma^*$
	for all $t<N$.
	
	\paragraph{Certification of the policy.} 
Fix an iteration $0\leq t<N$. For each $b\in\mathcal D$ with $b\leq t$,
let $j_b(t)=b\lfloor t/b\rfloor$ denote the most recent refresh time
at scale $b$. Since $U_\tau\geq T_\gamma U_\tau$ for all
$0\leq \tau\leq N$ and rewards are nonnegative, Lemma~\ref{lem:2} gives that 
\begin{align}
16\gamma\sqrt{
        \frac{\kappa\operatorname{Var}_{s,a}(D_b^{j_b(t)})}{m_b}}
    + \frac{16d_b\kappa}{m_b}
    \leq w_b^t(s)-\gamma P_{s,a}w_b^t\nonumber
\end{align}
for any $(s,a)$, where $D_b^{j_b(t)}=U_{j_b(t)-b}-U_{j_b(t)}$.
Combining this bound with the concentration bound on $\mathcal E$
yields, for every $(s,a)$,
\begin{align}
    2\gamma\beta_b^t(s,a)
    \leq 16\gamma\sqrt{
        \frac{\kappa\operatorname{Var}_{s,a}(D_b^{j_b(t)})}{m_b}}
    + \frac{16d_b\kappa}{m_b}
    \leq w_b^t(s)-\gamma P_{s,a}w_b^t,\label{eq:sc11}
\end{align}
 For $b>t$,  \eqref{eq:sc11}  holds trivially since $\beta_b^t=w_b^t=0$. 
Similarly, for the reference estimate of $P_{s,a}U_0$, we have
\begin{align}
    2\gamma\beta_0(s,a)
    \leq 16\gamma\sqrt{
        \frac{\kappa\operatorname{Var}_{s,a}(U_0)}{m_0}}
    + \frac{16d_0\kappa}{m_0}
    \leq w_0(s)-\gamma P_{s,a}w_0.
    \nonumber
\end{align}

 By the dyadic decomposition, we have
\begin{align}
    U_0-U_t
    &=\sum_{b\in\mathcal I_t}
    \left(U_{j_b(t)-b}-U_{j_b(t)}\right)
    =\sum_{b\in\mathcal I_t}D_b^{j_b(t)}.
    \nonumber
\end{align}
Expanding $\overline Q_t(s,a)$ and applying \eqref{eq:sc11},
we obtain
\begin{align}
    &\overline Q_t(s,a)-r(s,a)-\gamma P_{s,a}U_t
    \nonumber\\
    &=\gamma\left[\alpha+\mu_0(s,a)+\beta_0(s,a)
    -\sum_{b\in\mathcal I_t}
    \left(\mu_b^t(s,a)-\beta_b^t(s,a)\right)
    -P_{s,a}U_t\right]
    \nonumber\\
    &=\gamma\left[\mu_0(s,a)+\beta_0(s,a)
    -P_{s,a}(U_0-\alpha\mathbf{1})\right]
    +\gamma\sum_{b\in\mathcal I_t}
    \left[P_{s,a}D_b^{j_b(t)}
    -\mu_b^t(s,a)+\beta_b^t(s,a)\right]
    \nonumber\\
    &\leq 2\gamma\left(\beta_0(s,a)
    +\sum_{b\in\mathcal I_t}\beta_b^t(s,a)\right)
    \nonumber\\
    &\leq 2\gamma\left(\beta_0(s,a)
    +\sum_{b\in\mathcal D}\beta_b^t(s,a)\right)
    \nonumber\\
    &\leq w_0(s)-\gamma P_{s,a}w_0
    +\sum_{b\in\mathcal D}
    \left(w_b^t(s)-\gamma P_{s,a}w_b^t\right)
    \nonumber\\
    &=W_t(s)-\gamma P_{s,a}W_t.
    \label{eq:sc22}
\end{align}

	Write $\tau_t=2u(1-1/H)^t$ and let
	$C_t=\overline V_t-W_t-\tau_{t+1}\mathbf1$ be the candidate score at
	iteration $t$. By \eqref{eq:policy_update}, the final vector is
	$L=\max\{0,C_0,\ldots,C_{N-1}\}$, coordinatewise. We first prove by induction that
	\begin{equation}\label{eq:halve-common-L}
		U_t-W_t-\tau_t\mathbf1\le L
	\end{equation}
	for every $0\le t<N.$ 
	For the base case $t=0$, consider the last candidate. Lemma~\ref{lem:3}
	gives
	\[
	W_{N-1}+\tau_N\mathbf1
	\le (1/16+2e^{-4})u\mathbf1
	\le (u/2)\mathbf1.
	\]
	Since $\overline V_{N-1}\ge V_\gamma^*$, we have
	$L\ge C_{N-1}\ge V_\gamma^*-(u/2)\mathbf1$. The input bound
	$U_0\le V_\gamma^*+u\mathbf1$ therefore gives
	$U_0-L\le(3u/2)\mathbf1\le W_0+\tau_0\mathbf1$.
	
	Suppose \eqref{eq:halve-common-L} holds at iteration $t\geq 0$. Since
	$L\ge0$, $L\ge C_t$, and $\tau_t-\tau_{t+1}=\tau_t/H\le2u/H$,
	the slow update in \eqref{eq:slow_update} gives
	\[
	\begin{aligned}
		U_{t+1}-L
		&\le\max\{0,\,U_t-L-(2u/H)\mathbf1,\,\overline V_t-L\}
		\le W_t+\tau_{t+1}\mathbf1.
	\end{aligned}
	\]
	For $t+1<N$, Lemma~\ref{lem:3} gives $W_t\le W_{t+1}$, completing
	the induction. At $t=N-1$, the same inequality gives
	$U_N-L\le W_{N-1}+\tau_N\mathbf1\le(u/2)\mathbf1$.
	
	Now fix a state $s$ with $L(s)>0$. For some $t<N$, the retained
	action $a=\pi(s)=a_t(s)$ attained the score $L(s)=C_t(s)$.
Then we obtain
	\begin{align}
		L(s)
		&=\overline Q_t(s,a)-W_t(s)-\tau_{t+1}\le r(s,a)+\gamma P_{s,a}(U_t-W_t-\tau_t\mathbf1)\le r(s,a)+\gamma P_{s,a}L.\nonumber
	\end{align}
	If $L(s)=0$, the same bound holds for $\pi(s)$ because $r\ge0$ and
	$L\ge0$. Together with the bound at $t=N-1$, we learn that  $
	L\le T_{\gamma,\pi}L$. 
	Iterating the first inequality yields $L\le V_\gamma^\pi$. Since
	$V_\gamma^\pi\le V_\gamma^*\le U_N$, we conclude that
	\[
	0\le U_N-V_\gamma^\pi\le U_N-L\le(u/2)\mathbf1.
	\]
As a result, the return $(U_{N},\pi)$ satisfy that $0\leq U_N \leq H\textbf{1}$, $U_N \geq T_{\gamma} U_N$ and $0 \leq U_N - V_{\gamma}^{\pi}\leq (u/2)\textbf{1}$. The space  cost is analyzed in Section~\ref{sec:algorithm1}

\end{proof}

\begin{lemma}\label{lem:3}
	On every execution of Algorithm~\ref{alg:1}, the cumulative error
	bounds satisfy
	\[
	0\le W_0\le W_1\le\cdots\le W_{N-1}\le (u/16)\mathbf1.
	\]
\end{lemma}

\begin{proof} 
	The slow update in \eqref{eq:slow_update} ensures that
	$0\le U_t-U_{t+1}\le(2u/H)\mathbf1$. Consequently, for any $b\le t$, $
	0\le U_{t-b}-U_t\le d_b\mathbf1$  with $d_b=2bu/H$. We use this bound to establish monotonicity
	and then bound the size of $W_t$.
	
	\paragraph{Monotonicity.} Following the notation in the proof of Lemma~\ref{thm:3}, we use $w_b^t$ to denote the value of $w_b$ after the $t$-th value iteration for each $b\in \mathcal{D}$. As a result, $W_t = w_0 +\sum_{b\in \mathcal{D}} w_b^t$, where we recall that $w_0 = \operatorname{Err}(U_0, \min_{s}U_0(s) \textbf{1}; d_0,m_0)$. Then we prove the monotonicity for each $w_b^t$. It suffices to show that $w_b^{t} \geq w_b^{t-b}$ for each $b\mid t$ and $t\geq 1$.
   In the case $t = b$
    we have that $w_b^b \geq w_b^0 = 0$.
    In the case $t\geq 2b$, we have that 
    \begin{align}
    w_b^t  &= \operatorname{Err}\left(
        U_{t-b} + \frac{2tu}{H}\mathbf{1},
        U_t + \frac{2tu}{H}\mathbf{1};
        d_b, m_b
    \right);\nonumber
    \\    w_b^{t-b}  &= \operatorname{Err}\left(
        U_{t-2b} + \frac{2(t-b)u}{H}\mathbf{1},
        U_{t-b} + \frac{2(t-b)u}{H}\mathbf{1};
        d_b, m_b
    \right).\nonumber
    \end{align}
    By the slow update rule, we have that $U_{t-b} + \frac{2tu}{H} \textbf{1} \geq U_{t-2b} + \frac{2(t-b)u}{H}\textbf{1}$ and $U_t + \frac{2tu}{H}\textbf{1} \geq U_{t-b} +\frac{2(t-b)u}{H}\textbf{1}$.

	It then suffices to check that each coordinate of the function $\operatorname{Err}(F,G,d,m)$ is non-decreasing in both $F$ and $G$ such that $ 0 \leq F-G \leq d\textbf{1}$.
Fix some state $s\in \mathcal{S}$. Then the $s$-th dimension of $\operatorname{Err}(F,G,d,m)$ is \begin{align}
16 \sqrt{\frac{H\kappa}{m}\left(2d F(s) -\gamma (F(s) - G(s))^2 \right)  } + \frac{16Hd\kappa}{m}.\nonumber
\end{align}
    Noting that $\frac{\partial \left(2d F(s) -\gamma (F(s) - G(s))^2\right) }{\partial F(s)} = 2d -2\gamma (F(s) - G(s)) \geq 0$ and  $\frac{\partial \left(2d F(s) -\gamma (F(s) - G(s))^2\right) }{\partial G(s)} = 2\gamma (F(s) - G(s)) \geq 0$, we learn that  $2d F(s) -\gamma (F(s) - G(s))^2 $ is non-decreasing in both $F$ and $G$, which implies that $w_b^t \geq w_b^{t-b}$. The proof is finished.

	\paragraph{Bound of $W_t$.} For each $t\geq 1$ and $b\mid t, b\in \mathcal{D}$, we have that 
    \begin{align}
w_b^t
&= \operatorname{Err}\left(
    U_{t-b} + \frac{2tu}{H}\mathbf{1},
    U_t + \frac{2tu}{H}\mathbf{1}; d_b,m_b
    \right) \nonumber\\
&\leq 16\sqrt{\frac{2H\kappa d_b}{m_b}
    \left(U_{t-b}+\frac{2tu}{H}\mathbf{1}\right)}
    + \frac{16Hd_b\kappa}{m_b}\mathbf{1} \nonumber\\
&\leq \left(
    16\sqrt{\frac{18H^2\kappa d_b}{m_b}}
    + \frac{16Hd_b\kappa}{m_b}
    \right)\mathbf{1} \nonumber\\
&\leq \left(
    \frac{96u}{2^{12}\kappa}
    + \frac{32u^2}{2^{24}H\kappa^2}
    \right)\mathbf{1},\nonumber
    \end{align}
    where we use the bound that $U_{t-b} \leq U_0 \leq  H\textbf{1}$. 
	Recall that  $m_0\ge 2^{24}\kappa H^2d_0/u^2$. By definition, we have that 
\begin{align}
\|w_0\|_\infty
&= \left\|\operatorname{Err}(U_0,\alpha\mathbf{1};d_0,m_0)\right\|_\infty\leq 16\sqrt{\frac{2H^2\kappa d_0}{m_0}}
+ \frac{16Hd_0\kappa}{m_0}\leq \frac{16\sqrt{2}\,u}{2^{12}}
+ \frac{16u^2}{2^{24}H},
\nonumber
\end{align}
	where $\alpha = \min_s U_0(s)$ and $d_0 = \mathrm{span}(U_0)$.

	Finally, summing over $|\mathcal D|\le\kappa$ scales and using
	$u\le H$ and $\kappa\ge1$, we obtain
	\begin{align}
	\|W_t\|_\infty
	\le \left(\frac{16\sqrt{2}+96}{2^{12}}
	+\frac{48}{2^{24}}\right)u
	<\frac{u}{16}\nonumber
    \end{align}
    for every $0\leq t<N$. The proof is finished.
\end{proof}
\section{Conclusion}\label{sec:discussion}

For time-homogeneous MDPs, we show that model-free algorithms with access to a generative model can achieve optimal sample complexity up to logarithmic factors while using \(\widetilde{O}(SA)\) memory.
Our guarantees cover the full accuracy range \(0 < \varepsilon < H\) for discounted MDPs and require no prior bound on the optimal bias span for weakly communicating average-reward MDPs.
The key ingredient is a value-halving subroutine that combines slow value updates with a dyadic schedule for reusing estimates of value differences across iterations.

One open question is whether the same sample-complexity guarantees can be achieved with \(O(SA)\) stored values, eliminating the logarithmic memory overhead of our dyadic schedule.
Another is how to extend these ideas to online reinforcement learning, where exploration must ensure sufficient state-action coverage.

\section*{AI Statement}

This work was conducted with assistance from GPT-6.2 Astra. The conceptual framing and problem formulation were developed by the authors. The LLM assisted in developing the theoretical arguments, propositions, and conclusions. We reviewed all AI-assisted writing to ensure that it accurately presents our arguments and results. We take responsibility for the final content of this work, including text or artifacts produced with the aid of generative AI.

\clearpage
\bibliographystyle{plainnat}
\bibliography{references}

\begin{thebibliography}{42}
\providecommand{\natexlab}[1]{#1}
\providecommand{\url}[1]{\texttt{#1}}
\expandafter\ifx\csname urlstyle\endcsname\relax
  \providecommand{\doi}[1]{doi: #1}\else
  \providecommand{\doi}{doi: \begingroup \urlstyle{rm}\Url}\fi

\bibitem[Abounadi et~al.(2001)Abounadi, Bertsekas, and
  Borkar]{abounadi2001learning}
J.~Abounadi, D.~Bertsekas, and V.~S. Borkar.
\newblock Learning algorithms for {Markov} decision processes with average
  cost.
\newblock \emph{SIAM Journal on Control and Optimization}, 40\penalty0
  (3):\penalty0 681--698, 2001.

\bibitem[Agarwal et~al.(2020)Agarwal, Kakade, and Yang]{agarwal2020model}
Alekh Agarwal, Sham Kakade, and Lin~F. Yang.
\newblock Model-based reinforcement learning with a generative model is minimax
  optimal.
\newblock In \emph{Proceedings of the 33rd Conference on Learning Theory},
  pages 67--83, 2020.

\bibitem[Azar et~al.(2011)Azar, Munos, Ghavamzadeh, and Kappen]{azar2011speedy}
Mohammad~Gheshlaghi Azar, R{\'e}mi Munos, Mohammad Ghavamzadeh, and Hilbert~J.
  Kappen.
\newblock Speedy {Q}-learning.
\newblock In \emph{Advances in Neural Information Processing Systems}, pages
  2411--2419, 2011.

\bibitem[Azar et~al.(2013)Azar, Munos, and Kappen]{azar2013minimax}
Mohammad~Gheshlaghi Azar, R{\'e}mi Munos, and Hilbert~J. Kappen.
\newblock Minimax {PAC} bounds on the sample complexity of reinforcement
  learning with a generative model.
\newblock \emph{Machine Learning}, 91\penalty0 (3):\penalty0 325--349, 2013.

\bibitem[Even-Dar et~al.(2006)Even-Dar, Mannor, and Mansour]{evendar2006action}
Eyal Even-Dar, Shie Mannor, and Yishay Mansour.
\newblock Action elimination and stopping conditions for the multi-armed bandit
  and reinforcement learning problems.
\newblock \emph{Journal of Machine Learning Research}, 7\penalty0
  (39):\penalty0 1079--1105, 2006.

\bibitem[Feng et~al.(2019)Feng, Yin, and Yang]{feng2019does}
Fei Feng, Wotao Yin, and Lin~F Yang.
\newblock How does an approximate model help in reinforcement learning?
\newblock \emph{arXiv preprint arXiv:1912.02986}, 2019.

\bibitem[Jiao et~al.(2026)Jiao, Woo, Li, Joshi, and Chi]{jiao2026sample}
Yuchen Jiao, Jiin Woo, Gen Li, Gauri Joshi, and Yuejie Chi.
\newblock Sample complexity of average-reward {Q}-learning: From single-agent
  to federated reinforcement learning.
\newblock \emph{arXiv preprint arXiv:2601.13642}, 2026.

\bibitem[Jin et~al.(2024{\natexlab{a}})Jin, Gummadi, Zhou, and
  Blanchet]{jin2024feasible}
Ying Jin, Ramki Gummadi, Zhengyuan Zhou, and Jose Blanchet.
\newblock Feasible {Q}-learning for average reward reinforcement learning.
\newblock In \emph{Proceedings of the 27th International Conference on
  Artificial Intelligence and Statistics}, pages 1630--1638,
  2024{\natexlab{a}}.

\bibitem[Jin and Sidford(2020)]{jin2020efficiently}
Yujia Jin and Aaron Sidford.
\newblock Efficiently solving {MDPs} with stochastic mirror descent.
\newblock In \emph{Proceedings of the 37th International Conference on Machine
  Learning}, pages 4890--4900, 2020.

\bibitem[Jin and Sidford(2021)]{jin2021towards}
Yujia Jin and Aaron Sidford.
\newblock Towards tight bounds on the sample complexity of average-reward
  {MDPs}.
\newblock In \emph{Proceedings of the 38th International Conference on Machine
  Learning}, pages 5055--5064, 2021.

\bibitem[Jin et~al.(2024{\natexlab{b}})Jin, Karmarkar, Sidford, and
  Wang]{jin2024truncated}
Yujia Jin, Ishani Karmarkar, Aaron Sidford, and Jiayi Wang.
\newblock Truncated variance reduced value iteration.
\newblock In \emph{Advances in Neural Information Processing Systems}, pages
  117481--117508, 2024{\natexlab{b}}.

\bibitem[Kaelbling et~al.(1996)Kaelbling, Littman, and
  Moore]{kaelbling1996reinforcement}
Leslie~Pack Kaelbling, Michael~L. Littman, and Andrew~W. Moore.
\newblock Reinforcement learning: A survey.
\newblock \emph{Journal of Artificial Intelligence Research}, 4:\penalty0
  237--285, 1996.

\bibitem[Kakade(2003)]{kakade2003sample}
Sham~Machandranath Kakade.
\newblock \emph{On the Sample Complexity of Reinforcement Learning}.
\newblock PhD thesis, University College London, 2003.

\bibitem[Kearns and Singh(1998)]{kearns1998finite}
Michael Kearns and Satinder Singh.
\newblock Finite-sample convergence rates for {Q}-learning and indirect
  algorithms.
\newblock In \emph{Advances in Neural Information Processing Systems}, 1998.

\bibitem[Kozuno et~al.(2022)Kozuno, Yang, Vieillard, Kitamura, Tang, Mei,
  M{\'e}nard, Azar, Valko, Munos, Pietquin, Geist, and
  Szepesv{\'a}ri]{kozuno2022kl}
Tadashi Kozuno, Wenhao Yang, Nino Vieillard, Toshinori Kitamura, Yunhao Tang,
  Jincheng Mei, Pierre M{\'e}nard, Mohammad~Gheshlaghi Azar, Michal Valko,
  R{\'e}mi Munos, Olivier Pietquin, Matthieu Geist, and Csaba Szepesv{\'a}ri.
\newblock {KL}-entropy-regularized {RL} with a generative model is minimax
  optimal.
\newblock \emph{arXiv preprint arXiv:2205.14211}, 2022.

\bibitem[Lee et~al.(2025)Lee, Bravo, and Cominetti]{lee2025}
Jongmin Lee, Mario Bravo, and Roberto Cominetti.
\newblock Near-optimal sample complexity for {MDPs} via anchoring.
\newblock In \emph{Proceedings of the 42nd International Conference on Machine
  Learning}, pages 32907--32929, 2025.

\bibitem[Li et~al.(2024{\natexlab{a}})Li, Cai, Chen, Wei, and Chi]{li2024q}
Gen Li, Changxiao Cai, Yuxin Chen, Yuting Wei, and Yuejie Chi.
\newblock Is {Q}-learning minimax optimal? {A} tight sample complexity
  analysis.
\newblock \emph{Operations Research}, 72\penalty0 (1):\penalty0 222--236,
  2024{\natexlab{a}}.

\bibitem[Li et~al.(2024{\natexlab{b}})Li, Wei, Chi, and Chen]{li2024breaking}
Gen Li, Yuting Wei, Yuejie Chi, and Yuxin Chen.
\newblock Breaking the sample size barrier in model-based reinforcement
  learning with a generative model.
\newblock \emph{Operations Research}, 72\penalty0 (1):\penalty0 203--221,
  2024{\natexlab{b}}.

\bibitem[Li et~al.(2025)Li, Wu, and Lan]{li2025stochastic}
Tianjiao Li, Feiyang Wu, and Guanghui Lan.
\newblock Stochastic first-order methods for average-reward {Markov} decision
  processes.
\newblock \emph{Mathematics of Operations Research}, 50\penalty0 (4):\penalty0
  3125--3160, 2025.

\bibitem[Maurer and Pontil(2009)]{maurer2009empirical}
Andreas Maurer and Massimiliano Pontil.
\newblock Empirical {Bernstein} bounds and sample variance penalization.
\newblock In \emph{Proceedings of the 22nd Annual Conference on Learning
  Theory}, 2009.

\bibitem[Neu and Okolo(2024)]{neu2024unbounded}
Gergely Neu and Nneka Okolo.
\newblock Dealing with unbounded gradients in stochastic saddle-point
  optimization.
\newblock In \emph{Proceedings of the 41st International Conference on Machine
  Learning}, pages 37508--37530, 2024.

\bibitem[Sidford et~al.(2018{\natexlab{a}})Sidford, Wang, Wu, Yang, and
  Ye]{sidford2018near}
Aaron Sidford, Mengdi Wang, Xian Wu, Lin~F. Yang, and Yinyu Ye.
\newblock Near-optimal time and sample complexities for solving {Markov}
  decision processes with a generative model.
\newblock In \emph{Advances in Neural Information Processing Systems},
  2018{\natexlab{a}}.

\bibitem[Sidford et~al.(2018{\natexlab{b}})Sidford, Wang, Wu, and
  Ye]{sidford2018variance}
Aaron Sidford, Mengdi Wang, Xian Wu, and Yinyu Ye.
\newblock Variance reduced value iteration and faster algorithms for solving
  {Markov} decision processes.
\newblock In \emph{Proceedings of the Twenty-Ninth Annual ACM-SIAM Symposium on
  Discrete Algorithms}, pages 770--787, 2018{\natexlab{b}}.

\bibitem[Singh and Yee(1994)]{singh1994upper}
Satinder~P. Singh and Richard~C. Yee.
\newblock An upper bound on the loss from approximate optimal-value functions.
\newblock \emph{Machine Learning}, 16\penalty0 (3):\penalty0 227--233, 1994.

\bibitem[Sutton and Barto(1998)]{sutton1998reinforcement}
Richard~S. Sutton and Andrew~G. Barto.
\newblock \emph{Reinforcement Learning: An Introduction}.
\newblock MIT Press, 1998.

\bibitem[Tsitsiklis(1994)]{tsitsiklis1994asynchronous}
John~N. Tsitsiklis.
\newblock Asynchronous stochastic approximation and {Q}-learning.
\newblock \emph{Machine Learning}, 16:\penalty0 185--202, 1994.

\bibitem[Tuynman et~al.(2024)Tuynman, Degenne, and
  Kaufmann]{tuynman2024finding}
Adrienne Tuynman, R{\'e}my Degenne, and Emilie Kaufmann.
\newblock Finding good policies in average-reward {Markov} decision processes
  without prior knowledge.
\newblock In \emph{Advances in Neural Information Processing Systems}, pages
  109948--109979, 2024.

\bibitem[Wainwright(2019{\natexlab{a}})]{wainwright2019cone}
Martin~J. Wainwright.
\newblock Stochastic approximation with cone-contractive operators: Sharp
  $\ell_\infty$-bounds for {Q}-learning.
\newblock \emph{arXiv preprint arXiv:1905.06265}, 2019{\natexlab{a}}.

\bibitem[Wainwright(2019{\natexlab{b}})]{wainwright2019variance}
Martin~J. Wainwright.
\newblock Variance-reduced {Q}-learning is minimax optimal.
\newblock \emph{arXiv preprint arXiv:1906.04697}, 2019{\natexlab{b}}.

\bibitem[Wan et~al.(2021)Wan, Naik, and Sutton]{wan2021learning}
Yi~Wan, Abhishek Naik, and Richard~S. Sutton.
\newblock Learning and planning in average-reward {Markov} decision processes.
\newblock In \emph{Proceedings of the 38th International Conference on Machine
  Learning}, pages 10653--10662, 2021.

\bibitem[Wang et~al.(2022)Wang, Wang, and Yang]{wang2022reduction}
Jinghan Wang, Mengdi Wang, and Lin~F. Yang.
\newblock Near sample-optimal reduction-based policy learning for average
  reward {MDP}.
\newblock \emph{arXiv preprint arXiv:2212.00603}, 2022.

\bibitem[Wang(2017)]{wang2017primal}
Mengdi Wang.
\newblock Primal-dual $\pi$ learning: Sample complexity and sublinear run time
  for ergodic {Markov} decision problems.
\newblock \emph{arXiv preprint arXiv:1710.06100}, 2017.

\bibitem[Wang et~al.(2024)Wang, Blanchet, and Glynn]{wang2024optimal}
Shengbo Wang, Jose Blanchet, and Peter Glynn.
\newblock Optimal sample complexity for average reward {Markov} decision
  processes.
\newblock In \emph{Proceedings of the International Conference on Learning
  Representations}, 2024.

\bibitem[Watkins and Dayan(1992)]{watkins1992q}
Christopher J. C.~H. Watkins and Peter Dayan.
\newblock {Q}-learning.
\newblock \emph{Machine Learning}, 8\penalty0 (3-4):\penalty0 279--292, 1992.

\bibitem[Wei et~al.(2020)Wei, Jafarnia-Jahromi, Luo, Sharma, and
  Jain]{pmlr-v119-wei20c}
Chen-Yu Wei, Mehdi Jafarnia-Jahromi, Haipeng Luo, Hiteshi Sharma, and Rahul
  Jain.
\newblock Model-free reinforcement learning in infinite-horizon average-reward
  {Markov} decision processes.
\newblock In \emph{Proceedings of the 37th International Conference on Machine
  Learning}, volume 119, pages 10170--10180, 2020.

\bibitem[Zhang et~al.(2021)Zhang, Zhang, and Maguluri]{zhang2021finite}
Sheng Zhang, Zhe Zhang, and Siva~Theja Maguluri.
\newblock Finite sample analysis of average-reward {TD} learning and
  {Q}-learning.
\newblock In \emph{Advances in Neural Information Processing Systems}, pages
  1230--1242, 2021.

\bibitem[Zhang and Xie(2023)]{zhang2023sharper}
Zihan Zhang and Qiaomin Xie.
\newblock Sharper model-free reinforcement learning for average-reward {Markov}
  decision processes.
\newblock In \emph{Proceedings of the 36th Conference on Learning Theory},
  pages 5476--5477, 2023.

\bibitem[Zurek and Chen(2024)]{zurek2024span}
Matthew Zurek and Yudong Chen.
\newblock Span-based optimal sample complexity for weakly communicating and
  general average reward {MDPs}.
\newblock In \emph{Advances in Neural Information Processing Systems}, pages
  33455--33504, 2024.

\bibitem[Zurek and Chen(2025{\natexlab{a}})]{zurek2025alt}
Matthew Zurek and Yudong Chen.
\newblock The plug-in approach for average-reward and discounted {MDPs}:
  Optimal sample complexity analysis.
\newblock In \emph{Proceedings of the 36th International Conference on
  Algorithmic Learning Theory}, pages 1386--1387, 2025{\natexlab{a}}.

\bibitem[Zurek and Chen(2025{\natexlab{b}})]{zurek2025span}
Matthew Zurek and Yudong Chen.
\newblock Span-agnostic optimal sample complexity and oracle inequalities for
  average-reward {RL}.
\newblock In \emph{Proceedings of the 38th Conference on Learning Theory},
  pages 6156--6209, 2025{\natexlab{b}}.

\bibitem[Zurek and Chen(2026{\natexlab{a}})]{zurek2026bracketing}
Matthew Zurek and Yudong Chen.
\newblock {Bellman} residual bracketing: Resolving the sample complexity of
  discounted and average-reward {RL}.
\newblock \emph{arXiv preprint arXiv:2611.19566}, 2026{\natexlab{a}}.

\bibitem[Zurek and Chen(2026{\natexlab{b}})]{zurek2026optimal}
Matthew Zurek and Yudong Chen.
\newblock Optimal model-free learning in average-reward mdps via bellman
  sharpness.
\newblock \emph{arXiv preprint arXiv:2612.02786}, 2026{\natexlab{b}}.

\end{thebibliography}

\clearpage
\appendix
\section{Technical Lemmas}\label{app:A}
\begin{lemma}\label{lem:1}
Fix $(s,a)$, $d\ge0$, an integer $m\ge2$, and $D\in[0,d]^S$ before sampling. Draw $Y_1,\ldots,Y_m$ independently from $P(\cdot\mid s,a)$ and define $\mu(s,a)=\frac1m\sum_{i=1}^m D(Y_i)$, $\widehat v(s,a)=\frac1{m-1}\sum_{i=1}^m(D(Y_i)-\mu(s,a))^2$, $\beta(s,a)=\sqrt{\frac{2\widehat v(s,a)\kappa}{m}}+\frac{7d\kappa}{3(m-1)}$, and $\Var_{s,a}(D)=P_{s,a}(D^2)-(P_{s,a}D)^2$. With probability at least $1-\frac{\delta}{8SAH\lceil\log_2(H/\varepsilon)\rceil}$,
\[
 |\mu(s,a)-P_{s,a}D|\le\beta(s,a)
 \le8\left(\sqrt{\frac{\Var_{s,a}(D)\kappa}{m}}+\frac{d\kappa}{m}\right).
\]
For $d=0$, set $\mu=\widehat v=\beta=0$ without sampling.
\end{lemma}

\begin{proof}
Fix $(s,a)$. For $d=0$, the claim holds trivially. Suppose $d>0$. Since $D/d\in[0,1]^S$, its sample mean, sample variance, and population variance are $\mu(s,a)/d$, $\widehat v(s,a)/d^2$, and $\Var_{s,a}(D)/d^2$, respectively. Applying Theorem 4 of \citet{maurer2009empirical} to $D/d$ and $1-D/d$, and Theorem 10 to $D/d$, respectively, gives
\[
\begin{aligned}
\Prob\!\left\{\frac{P_{s,a}D-\mu(s,a)}{d}>\sqrt{\frac{2\widehat v(s,a)\kappa}{md^2}}+\frac{7\kappa}{3(m-1)}\right\}&\le2e^{-\kappa},\\
\Prob\!\left\{\frac{\mu(s,a)-P_{s,a}D}{d}>\sqrt{\frac{2\widehat v(s,a)\kappa}{md^2}}+\frac{7\kappa}{3(m-1)}\right\}&\le2e^{-\kappa},\\
\Prob\!\left\{\frac{\sqrt{\widehat v(s,a)}}{d}>\frac{\sqrt{\Var_{s,a}(D)}}{d}+\sqrt{\frac{2\kappa}{m-1}}\right\}&\le e^{-\kappa}.
\end{aligned}
\]
By the choice of $\kappa$, we have $5e^{-\kappa}\le5\cdot2^{-\kappa}\le\delta/(8SAH\lceil\log_2(H/\varepsilon)\rceil)$. A union bound gives, with probability at least $1-\frac{\delta}{8SAH\lceil\log_2(H/\varepsilon)\rceil}$, $|\mu(s,a)-P_{s,a}D|\le\beta(s,a)$ and $\sqrt{\widehat v(s,a)}\le\sqrt{\Var_{s,a}(D)}+d\sqrt{2\kappa/(m-1)}$. Therefore,
\[
\begin{aligned}
\beta(s,a)
&=\sqrt{\frac{2\widehat v(s,a)\kappa}{m}}+\frac{7d\kappa}{3(m-1)}\\
&\le\sqrt{\frac{2\kappa\Var_{s,a}(D)}{m}}+\frac{2d\kappa}{\sqrt{m(m-1)}}+\frac{7d\kappa}{3(m-1)}\\
&\le\sqrt{\frac{2\kappa\Var_{s,a}(D)}{m}}+\left(2\sqrt2+\frac{14}{3}\right)\frac{d\kappa}{m}\\
&\le8\left(\sqrt{\frac{\kappa\Var_{s,a}(D)}{m}}+\frac{d\kappa}{m}\right).
\end{aligned}
\]
Thus both inequalities hold simultaneously with the stated probability.
\end{proof}

\begin{lemma}\label{lem:2}
	Fix $d\ge0$ and an integer $m\ge2$. Suppose that
	$0\le G\le F\le9H\cdot \mathbf1$, $D=F-G\le d \mathbf1$, and $
	F(s)\ge\gamma P_{s,a}F$ and $G(s)\ge\gamma P_{s,a}G$
for all $(s,a)$.
	Then $w=\mathsf{Err}(F,G;d,m)$ defined in \eqref{eq:12} satisfies
	\begin{equation}\label{eq:halve-block-drift}
		w(s)-\gamma P_{s,a}w
		\ge 16\gamma\sqrt{\frac{\kappa\operatorname{Var}_{s,a}(D)}{m}}
		+\frac{16d\kappa}{m}
	\end{equation}
	for all $(s,a)$.
\end{lemma}

\begin{proof} Recall that
	\[
w =	\mathsf{Err}(F,G;d,m)
	=16\sqrt{\frac{H\kappa}{m}\left(2dF-\gamma(F-G)^2\right)}
	+\frac{16Hd\kappa}{m}\mathbf1.
	\]

    Suppose $d>0$ and set
	$R=2dF-\gamma D^2$, with the square taken coordinatewise.
	Since $D^2\le dD\le dF$, we have $R\ge0$.
	
	Fix $(s,a)$ and write $P=P_{s,a}$. Expanding the variance gives
	\[
	\begin{aligned}
		&R(s)-\gamma PR-\gamma^2\operatorname{Var}_{s,a}(D)\\
		&=2d\bigl(F(s)-\gamma PF\bigr)-\gamma D(s)^2+\gamma^2(PD)^2\\
		&=\bigl(2d-D(s)-\gamma PD\bigr)\bigl(F(s)-\gamma PF\bigr)+\bigl(D(s)+\gamma PD\bigr)\bigl(G(s)-\gamma PG\bigr)
		+(1-\gamma)D(s)^2\\
		&\ge0.
	\end{aligned}
	\]
	The last inequality follows from $0\le D(s)+\gamma PD\le2d$
	and the assumptions on $F$ and $G$.
	
	To bound the square-root term in $\mathsf{Err}$, set $x=R(s)$ and
	$y=PR$. The preceding inequality gives $x\ge\gamma y$, so
	$\sqrt{x}-\gamma\sqrt{y}\ge0$. The identity
	\[
	(\sqrt{x}-\gamma\sqrt{y})^2
	=(1-\gamma)(x-\gamma y)+\gamma(\sqrt{x}-\sqrt{y})^2
	\]
	therefore implies
	$\sqrt{x}-\gamma\sqrt{y}\ge\sqrt{(1-\gamma)(x-\gamma y)}$.
	Using Jensen's inequality $P\sqrt R\le\sqrt{PR}$ and
	$H(1-\gamma)=1$, we obtain
	\[
	\sqrt{H R(s)}-\gamma P\sqrt{H R}
	\ge\sqrt{R(s)-\gamma PR}
	\ge\gamma\sqrt{\operatorname{Var}_{s,a}(D)}.
	\]
	That is,
	\[
	\begin{aligned}
		\sqrt{H\bigl(2dF(s)-\gamma D(s)^2\bigr)}
		-\gamma P\sqrt{H\bigl(2dF-\gamma D^2\bigr)}&\ge
		\sqrt{2dF(s)-\gamma D(s)^2-\gamma P\bigl(2dF-\gamma D^2\bigr)}\\
		&\ge \gamma\sqrt{\operatorname{Var}_{s,a}(D)}.
	\end{aligned}
	\]
Multiplying by $16\sqrt{\kappa/m}$ and using $H(1-\gamma)=1$, 
we obtain
\begin{align}
    w(s)-\gamma Pw
    &= 16\sqrt{\frac{\kappa}{m}}
    \left(\sqrt{HR(s)}-\gamma P\sqrt{HR}\right)
    + (1-\gamma)\frac{16Hd\kappa}{m}
    \nonumber\\
    &\geq 16\gamma\sqrt{\frac{\kappa\operatorname{Var}_{s,a}(D)}{m}}
    + \frac{16d\kappa}{m}.
    \nonumber
\end{align}
This completes the proof.
\end{proof}

\section{{Proof of Theorem~\ref{thm:1}}}\label{app:D}

Recall that $K = \left\lceil \log_2(H/\epsilon)\right\rceil$.
Let $u_\ell=H2^{-\ell}$ for $0\le \ell\le K$.
At epoch $\ell$, for $0\le \ell<K$, Algorithm~\ref{alg:2}
calls $\mathsf{Halve}(H,u_\ell,U_\ell)$ and obtains
$(U_{\ell+1},\pi_{\ell+1})$.
The initial estimate $U_0=H\one$ satisfies $U_0\ge T_\gamma U_0$ and
$0\le U_0-V_\gamma^*\le u_0\one$.

Given that the preceding epochs have succeeded, Lemma~\ref{thm:3}
applies at epoch $\ell$ with conditional failure probability at most
$\delta/K$. On success, $0\le U_{\ell+1}\le H\one$,
$U_{\ell+1}\ge T_\gamma U_{\ell+1}$, and
\[
0\le U_{\ell+1}-V_\gamma^*
\le U_{\ell+1}-V_\gamma^{\pi_{\ell+1}}
\le u_{\ell+1}\one.
\]
Thus $U_{\ell+1}$ satisfies the input conditions for the next epoch.
Taking a union bound over the $K$ epochs, we obtain, with probability
at least $1-\delta$,
\[
0\le V_\gamma^*-V_\gamma^{\pi_K}
\le U_K-V_\gamma^{\pi_K}\le u_K\one\le\varepsilon\one.
\]

Since $\varepsilon/2<u_K\le\varepsilon$, the geometric sums satisfy $
\sum_{\ell=0}^{K-1}\frac{1}{u_\ell}<\frac{2}{\varepsilon}$, and $
\sum_{\ell=0}^{K-1}\frac{1}{u_\ell^2}<\frac{4}{3\varepsilon^2}.$ 
On the same success event, $V_\gamma^*\le U_\ell\le V_\gamma^*+u_\ell\one$,
so $\spn(U_\ell)\le\spn(V_\gamma^*)+u_\ell$. Summing the sample bounds in
Lemma~\ref{thm:3} gives
\begin{align}
O\!\left(SAH^2\left[
\frac{\kappa\spn(V_\gamma^*)}{\varepsilon^2}
+\frac{\kappa^4}{\varepsilon}\right]\right).\label{eq:spandep}
\end{align}
On every execution, the clipping rule gives $\spn(U_\ell)\le H$.
Using this bound in the same sum and recalling that $\varepsilon<H$
yields the worst-case sample complexity
$O(SAH^3\kappa^4/\varepsilon^2)=\Oh(SAH^3/\varepsilon^2)$.

Algorithm~\ref{alg:2} reuses the workspace of Algorithm~\ref{alg:1}
and retains only $(U,\pi)$ between calls, so its memory complexity
is $O(SA\log(2H))$.

\section{Proof of Theorem~\ref{thm:2}}\label{app:E}

Normalize $h^*$ so that $\min_s h^*(s)=0$ and
$\max_s h^*(s)=\spn(h^*)$. For a horizon $H$ and discount factor
$\gamma=1-1/H$, set $F=H\rho^*\one+h^*$. The average-reward
Bellman equation and $0\le P_a h^*\le\spn(h^*)\one$ give
\[
F-\frac{\spn(h^*)}{H}\one\le T_\gamma F\le F.
\]
It follows that
\[
T_\gamma\bigl(F-\spn(h^*)\one\bigr)
=T_\gamma F-\gamma\spn(h^*)\one
\ge F-\spn(h^*)\one.
\]
Iterating these Bellman inequalities yields
\[
H\rho^*\one+h^*-\spn(h^*)\one
\le V_\gamma^*\le H\rho^*\one+h^*.
\]
In particular, $\spn(V_\gamma^*)\le 2\spn(h^*)$ (Lemma 2 in \cite{pmlr-v119-wei20c}). Evaluating the
lower bound at a state maximizing $h^*$ also gives
$H\rho^*\le\max_s V_\gamma^*(s)$.

At round $k$, Algorithm~\ref{alg:3} calls Algorithm~\ref{alg:2}
with horizon $H_k=2^{k+1}$, target accuracy $\varepsilon H_k/8$,
and failure probability $\delta_k=\delta/2^{k+1}$. Since
$\sum_{k\ge0}\delta_k=\delta$, with probability at least $1-\delta$
every executed call satisfies the guarantees in Appendix~\ref{app:D}.
On this event, fix a round  $k$ and write $H=H_k$ and $\gamma=1-1/H$.
The returned pair $(U,\pi)$ satisfies
\[
U\ge V_\gamma^*,\qquad
0\le U-V_\gamma^\pi\le(\varepsilon H/8)\one.
\]
Thus $\rho^*\le\max_s U(s)/H$. To bound the average reward of $\pi$,
define $V=V_\gamma^\pi$ and let $P_{\pi}$ denote the transition model under $\pi$. Its Bellman equation gives the coordinatewise
bound
\[
r_\pi=(I-P_\pi)V+H^{-1}P_\pi V
\ge (I-P_\pi)V+H^{-1}\bigl(\min_{s'}V(s')\bigr)\one.
\]
Starting from any state $s$ and averaging over $T$ steps, the first
term on the right contributes
$(V(s)-\mathbb E_s^\pi[V(s_T)])/T$, which tends to zero. Hence
$\rho^\pi(s)\ge\min_{s'}V(s')/H
\ge\min_{s'}U(s')/H-\varepsilon/8$. Combining the two bounds gives
\[
0\le\rho^*-\rho^\pi(s)
\le\frac{\spn(U)}{H}+\frac{\varepsilon}{8}.
\]
The stopping condition $\spn(U)/H\le7\varepsilon/8$ therefore
certifies that the returned policy is $\varepsilon$-optimal.

It remains to bound the horizon at which the algorithm stops.
Since $V_\gamma^*\le U\le V_\gamma^*+(\varepsilon H/8)\one$,
\[
\frac{\spn(U)}{H}
\le\frac{\spn(V_\gamma^*)}{H}+\frac{\varepsilon}{8}
\le\frac{2\spn(h^*)}{H}+\frac{\varepsilon}{8}.
\]
Let $k^*$ be the first round with $H_{k^*}\ge 8\spn(h^*)/\varepsilon$.
At this horizon the right-hand side is at most $3\varepsilon/8$,
so the algorithm stops no later than round $k^*$. Since the horizons
double, $H_{k^*}<16\spn(h^*)/\varepsilon$.

For the sample count, the largest confidence parameter through
round $k^*$ is
\[
\kappa_{k^*}
=\left\lceil\log_2
\frac{256SAH_{k^*}^2\lceil\log_2(8/\varepsilon)\rceil}{\delta}
\right\rceil.
\]
Applying the span-dependent sample bound \eqref{eq:spandep} from Appendix~\ref{app:D}
at accuracy $\varepsilon H_k/8$ and using
$\spn(V_{1-1/H_k}^*)\le 2\spn(h^*)$, we obtain a total sample bound of
\[
O\!\left(
SA\sum_{k=0}^{k^*}
\left[\frac{\kappa_{k^*}\spn(h^*)}{\varepsilon^2}
+\frac{\kappa_{k^*}^4H_k}{\varepsilon}\right]\right)
=O\!\left(\frac{SA\spn(h^*)\kappa_{k^*}^4}{\varepsilon^2}\right).
\]
The last step uses $k^*+1=\log_2 H_{k^*}\le\kappa_{k^*}$ and
$\sum_{k=0}^{k^*}H_k<2H_{k^*}<32\spn(h^*)/\varepsilon$. Since
$\kappa_{k^*}=O\!\left(\log\!\left(
SA\spn(h^*)/(\delta\varepsilon)\right)\right)$, the sample
complexity is $\Oh(SA\spn(h^*)/\varepsilon^2)$. Reusing the workspace
across calls gives memory complexity
$$O(SA\log(2H_{k^*}))=O\!\left(SA\log(2\spn(h^*)/\varepsilon)\right).$$

Finally, Algorithm~\ref{alg:3} terminates almost surely. For each
$k\ge k^*$, a successful call at round $k$ satisfies the stopping
condition. Conditional on reaching that round, the fresh call fails
with probability at most $\delta_k$. Thus the probability of never
terminating is at most $\delta_k$ for every $k\ge k^*$, and
$\delta_k\to0$.

\end{document}